\ifdefined\pdfminorversion
  \ifnum\pdfminorversion<7 \pdfminorversion=7\relax\fi
\fi
\RequirePackage{fix-cm}
\documentclass[letterpaper,10pt,twocolumn]{article}
\usepackage[letterpaper,textwidth=7.16in,top=0.65in,bottom=0.74in,footskip=23pt]{geometry}
\usepackage{times,amsmath,amssymb,graphicx,booktabs}
\usepackage[table]{xcolor}
\usepackage{microtype}
\usepackage[sort&compress,numbers]{natbib}
\usepackage{titlesec,caption,placeins,flushend}
\usepackage[pagebackref,breaklinks=true,bookmarksnumbered=true]{hyperref}
\definecolor{Ink}{HTML}{142F42}
\definecolor{Accent}{HTML}{006C67}
\definecolor{Link}{HTML}{225B87}
\definecolor{Wash}{HTML}{E5F3F0}
\hypersetup{pdftitle={SIFT-4D: Learning Selective Transfer for Feed-forward 4D Reconstruction and Tracking in Real-world Videos},
 pdfauthor={Xunzhi Zheng and Dan Xu},pdfsubject={4D reconstruction and world-coordinate point tracking},
 colorlinks=true,linkcolor=Link,citecolor=Accent,urlcolor=Link}
\titleformat{\section}{\large\bfseries\color{Ink}}{\thesection.}{.45em}{}
\titleformat{\subsection}{\fontsize{11}{12.4}\selectfont\bfseries\color{Ink}}{\thesubsection.}{.45em}{}
\titleformat{\paragraph}[runin]{\bfseries}{}{0pt}{}
\titlespacing*{\section}{0pt}{10pt plus 2pt minus 2pt}{5pt}
\titlespacing*{\subsection}{0pt}{8pt plus 1.5pt minus 1pt}{4pt}
\titlespacing*{\paragraph}{0pt}{5pt plus 1pt minus 1pt}{.48em}
\DeclareCaptionJustification{sift}{\rightskip=0pt\relax\parfillskip=0pt plus .46\hsize\relax}
\definecolor{rank1}{RGB}{255,199,199}
\definecolor{rank2}{RGB}{255,222,173}
\definecolor{rank3}{RGB}{255,244,173}
\newcommand{\rank}[2]{\begingroup\setlength{\fboxsep}{.45pt}\colorbox{rank#1}{\strut#2}\endgroup}
\let\SIFTrank\rank
\let\GeoRank\rank
\newcommand{\ours}{\textbf{SIFT-4D}}
\newcommand{\resulttablefont}{\linespread{1}\fontsize{7.32}{8.7}\selectfont}
\newcommand{\pairval}[2]{\makebox[2.9em][c]{#1}\kern.08em/\kern.08em\makebox[2.9em][c]{#2}}

\begin{document}
\raggedbottom
\setlength{\abovedisplayskip}{5pt plus 2pt minus 2pt}
\setlength{\belowdisplayskip}{5pt plus 2pt minus 2pt}
\setlength{\abovedisplayshortskip}{2pt plus 2pt}
\setlength{\belowdisplayshortskip}{4pt plus 2pt minus 1pt}
\twocolumn[{%
\begin{minipage}{\textwidth}
\centering
{\fontsize{19.3}{22.0}\selectfont\bfseries\color{Ink}%
\textcolor{Accent}{SIFT-4D:} Learning Selective Transfer for Feed-forward\\
4D Reconstruction and Tracking in Real-world Videos\par}
\vspace{7pt}
{\fontsize{12}{14}\selectfont\bfseries
Xunzhi Zheng\hspace{2.2em}Dan Xu\textsuperscript{\normalfont$\dagger$}\par}
\vspace{3pt}
{\fontsize{11}{13}\selectfont The Hong Kong University of Science and Technology (HKUST)\par}
\vspace{1pt}
{\small\ttfamily\href{mailto:xzhengba@connect.ust.hk}{xzhengba@connect.ust.hk}%
\hspace{1.6em}\href{mailto:danxu@cse.ust.hk}{danxu@cse.ust.hk}\par}
\vspace{5pt}
\includegraphics[width=\linewidth]{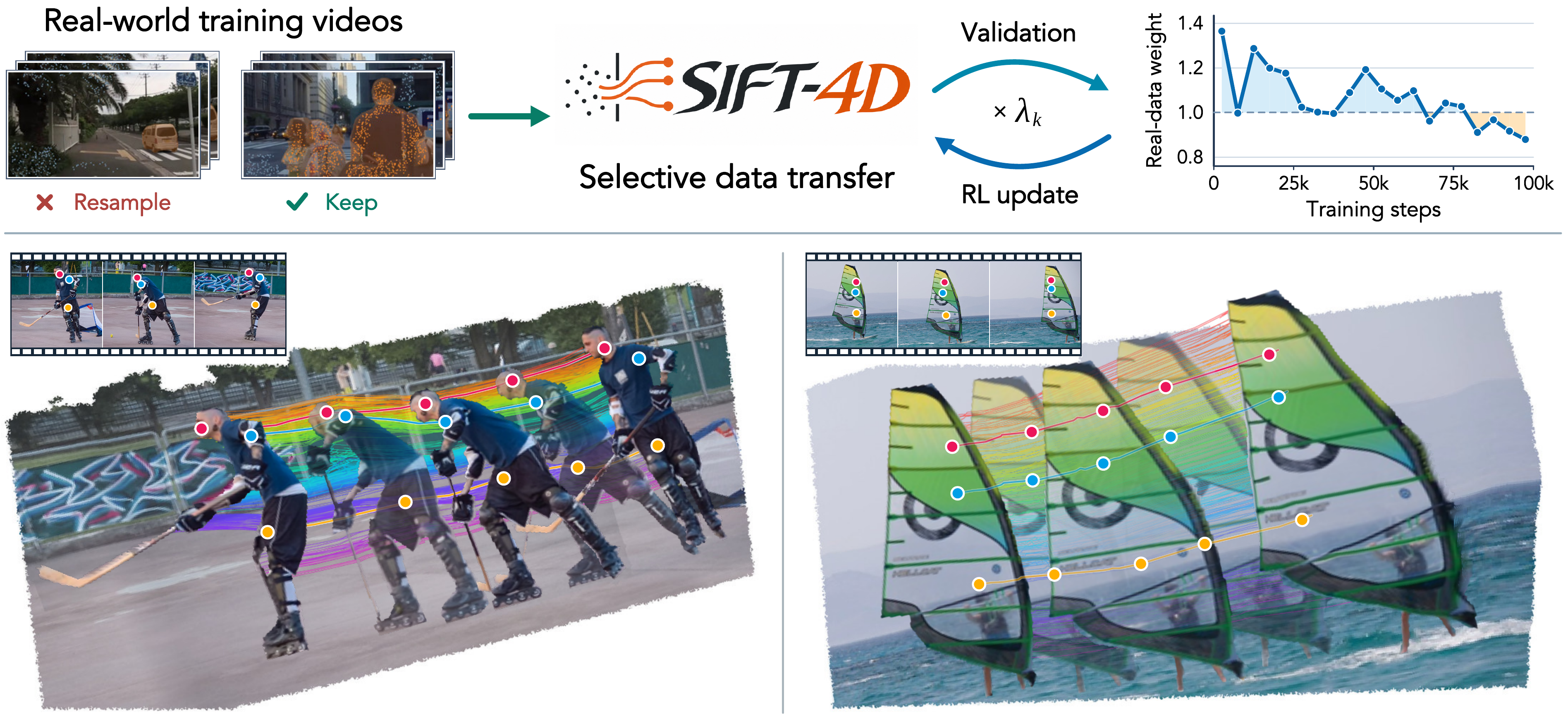}\par
\captionsetup{hypcap=false}
\captionof{figure}{\textbf{Selective data transfer from real-world videos.} SIFT-4D selects clips with sufficient motion supervision. An RL policy adjusts the real-data loss weight using validation feedback. The lower panels show 4D reconstruction and tracking of complex human motion in \emph{Hockey} (left) and low-texture objects and backgrounds in \emph{Surf} (right), demonstrating robust feed-forward generalization to in-the-wild videos.}
\label{fig:overview}\vspace{5.3pt}
\end{minipage}\par
}]
\begingroup
\renewcommand{\thefootnote}{\ensuremath{\dagger}}\NoHyper\footnotetext{Corresponding author.}\endNoHyper
\endgroup
% Favor fuller paragraph endings and avoid splitting the final word.
\setlength{\parfillskip}{0pt plus .46\columnwidth}
\finalhyphendemerits=50000
{\centering\large\bfseries Abstract\par}\vspace{4pt}\noindent
Robust 4D reconstruction and tracking are crucial for understanding the dynamic world. While recent feed-forward 4D models scale effectively on synthetic data, adapting them to real-world videos remains largely underexplored. Visual foundation models can provide rich and diverse pseudo-labels from real-world videos to complement training data; however, these labels are inherently noisy, redundant, and unevenly distributed across geometry and motion supervision. Thus, effectively transferring this real-world knowledge without causing imbalanced learning or capability degradation remains a critical challenge. We introduce SIFT-4D, a reinforcement learning framework for selective knowledge transfer from real-world videos. \mbox{SIFT-4D} combines motion-aware filtering and supervision with a lightweight policy that dynamically adjusts the contribution of real-world data during training. Guided by a validation-based reward, this policy closes the loop between model performance and data utilization, enabling the transfer process to adapt to the model’s evolving learning needs. Compared to state-of-the-art methods, our approach reduces the end-point error (EPE) in world-coordinate tracking by 47.6\% on real-world Stereo4D videos and 12.1\% on WorldTrack, while also achieving competitive performance in camera pose estimation for dynamic scenes and 3D reconstruction of static scenes. The project page is available at \href{https://zhengxunzhi.github.io/sift4d/}{\textcolor{Accent}{https://zhengxunzhi.github.io/sift4d/}}.

\section{Introduction}
\label{sec:intro}

Feed-forward 4D reconstruction and tracking models provide an efficient way to recover scene geometry and its temporal evolution from video, which is central to understanding the dynamic world. Recent methods~\cite{sucar2026vdpm,luo20264rc,zhang2026d4rt,jiang2026omnix,liu2026traceanything,feng2025st4rtrack,karhade2026any4d,lu2026track4world,lin2026sm4rt,fradlin2026arrow} have made substantial progress toward this goal through unified architectures, flexible queries, and expressive trajectory representations. While these advances establish powerful mechanisms for modeling dynamic scenes, their capabilities ultimately depend on the supervision from which they learn. As obtaining accurate 3D motion annotations from real videos remains difficult, synthetic data has become the principal source of motion supervision. Besides training on the regular point tracking dataset, OmniX~\cite{jiang2026omnix} and Syn4D~\cite{jiang2026syn4d} curate more realistic and diverse synthetic scenes with detailed geometry and dense motion tracking ground truth. However, accurate supervision within a simulated world does not ensure that a model captures the diversity of motion and appearance encountered in real videos. Moreover, although existing benchmarks include real-world captures, cross-domain generalization across diverse real scenes remains largely underexplored. Indeed, our unified evaluation on held-out Stereo4D
videos~\cite{jin2025stereo4d} reveals that these models
still struggle to recover accurate 3D geometry and
object motion in real-world scenes.
This motivates a complementary direction to architectural innovation and synthetic data expansion: learning from the geometry and motion of the real world itself. 

Visual foundation models make this increasingly feasible by extracting dense geometric estimates and motion correspondences from unlabeled real-world videos. Prior works such as MoSca~\cite{lei2025mosca} and Shape of Motion~\cite{wang2025shapeofmotion} demonstrate that these complementary priors can be consolidated via per-scene optimization into coherent 4D representations. As exemplified by Stereo4D~\cite{jin2025stereo4d}, this same source of knowledge offers an opportunity to scale up the training of feed-forward models. Yet turning raw pseudo-labels into effective training supervision presents a distinct challenge. Our analysis reveals that rich geometric annotations frequently coexist with sparse supervision on moving objects; a video may contain prominent dynamic motion while its valid trajectories predominantly track the static background (Fig.~\ref{fig:overview}). Consequently, naively enlarging the training set merely reinforces capabilities that are already well-supervised without addressing the model's core deficiencies. Moreover, supervision that benefits static geometry does not contribute equally to dynamic motion learning, and the utility of specific samples shifts as training progresses.
We therefore argue that effectively exploiting real-world data requires more than collecting pseudo-labels and mixing them into a static training distribution. It requires \textbf{selective transfer}: dynamically identifying informative supervision and modulating its contribution according to the model's evolving needs. This perspective reframes the central challenge around a core question: 

\emph{how can feedback during training guide the curation and weighting of real-world pseudo-labels to improve feed-forward 4D reconstruction and tracking?}

To this end, we present SIFT-4D, a selective transfer framework that enables feed-forward 4D models to progressively acquire and refine real-world capabilities. Our framework is guided by three goals: (i) identifying effective motion supervision in real-world videos, (ii) adapting its contribution to the model's evolving learning needs, and (iii) guiding this adaptation toward target capabilities. SIFT-4D combines motion-aware supervision with a reinforcement learning (RL) controller, connecting data utilization and capability development through a closed feedback loop (Fig.~\ref{fig:overview}).

First, we introduce motion-aware supervision to make noisy, uneven real-world motion labels effective for training. Using moving-object masks, we evaluate online whether available 3D trajectories sufficiently cover dynamic regions, filtering out windows with inadequate motion supervision. For retained windows, we directly supervise 3D displacements while upweighting moving trajectories. Coupling the selection of informative video windows with a dynamics-focused objective allows real-world motion to drive learning despite the prevalence of static background observations.

Second, we introduce validation-guided transfer control to dynamically regulate real-world supervision throughout training. Because overfitting to noisy real-world labels harms generalization—and neither training loss nor gradient conflict serves as a reliable proxy for test performance—our controller is driven directly by target capability gains, specifically 3D point localization and motion displacement measured on held-out validation videos.
A lightweight MLP uses training progress and normalized validation errors to parameterize a Gaussian policy over a shared real-data loss weight. We hold this weight fixed within each training interval, matching the control granularity to sparse validation feedback. At interval boundaries, normalized validation improvements update the policy through REINFORCE~\cite{williams1992simple} with a moving-average baseline. This closes the loop between training, evaluation, and transfer without additional inference overhead.

We train SIFT-4D on a mixture of synthetic and real-world data and evaluate its tracking performance on Stereo4D~\cite{jin2025stereo4d} and WorldTrack~\cite{feng2025st4rtrack}, alongside camera pose and geometry reconstruction on several benchmarks. Our experiments demonstrate that selective transfer substantially improves real-world 4D capabilities. Our main contributions are:
\begin{itemize}
\item Closed-Loop Selective Transfer: We introduce SIFT-4D, a framework that enables feed-forward 4D models to learn from real-world videos by coupling data utilization with target capability development.
\item Motion-Aware Supervision: We combine online window filtering with motion-focused displacement learning, turning uneven real-world motion labels into an effective training signal for tracking moving objects.
\item Validation-Guided RL Control: We propose an interval-level reinforcement learning controller that dynamically adapts real-data weighting to the model's evolving state using sparse validation feedback.
\end{itemize}

\begin{figure*}[t]
\centering
\includegraphics[width=\linewidth]{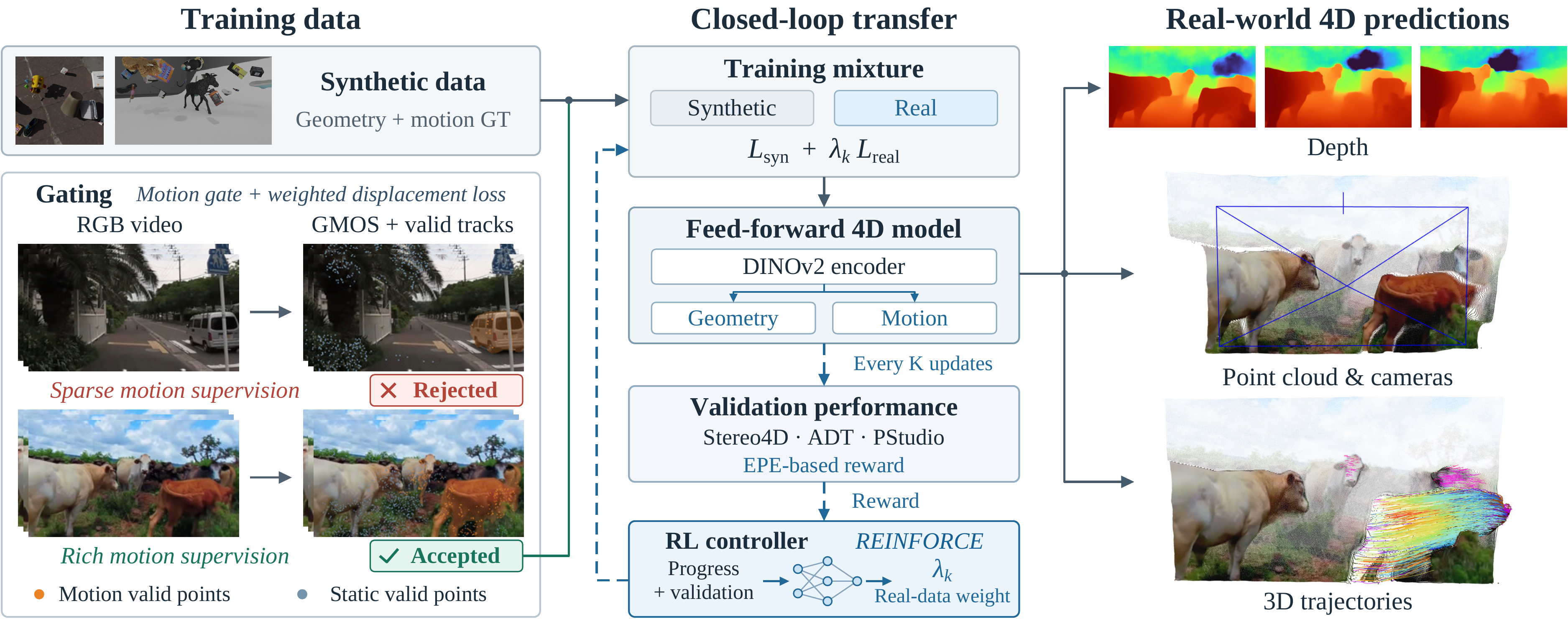}
\caption{\textbf{Overview of SIFT-4D.}
    We adapt a feed-forward 4D model using synthetic supervision and
    pseudo-labeled real-world videos. GMOS-guided gating retains windows
    with sufficient motion supervision, while a motion-weighted
    displacement loss emphasizes moving objects. For every $K$ training
    updates, a controller uses validation feedback to adjust a shared
    weight on real-data losses as training progresses. The trained model
    predicts depth, camera, point cloud and 3D trajectories from input videos.}
\label{fig:method_overview}
\end{figure*}

% Keep the tighter spacing local to the main paper.
\begingroup
\setlength{\textfloatsep}{8pt plus 2pt minus 2pt}
\setlength{\dbltextfloatsep}{8pt plus 2pt minus 2pt}
\setlength{\abovedisplayskip}{3.5pt plus 2pt minus 2pt}
\setlength{\belowdisplayskip}{3.5pt plus 2pt minus 2pt}
\linespread{0.945}\selectfont
\section{Related Works}
\label{sec:related_work}

\noindent\textbf{Feed-forward 4D reconstruction and tracking.}
Recent work has advanced 3D reconstruction from unposed images through
dense correspondence estimation~\cite{wang2024dust3r,leroy2024mast3r,zheng2025flownerf}
and feed-forward geometry prediction~\cite{yang2025fast3r,wang2025vggt,wang2026flashvggt,liu2027entity3r}.
Reconstructing dynamic scenes from monocular videos~\cite{wang2025shapeofmotion,jiang2025geo4d,liu2026mono4dgshdr,mi2026one4d}
further requires distinguishing object motion from camera-induced image motion~\cite{zhang2025monst3r,li2025megasam}.
Feed-forward 4D models jointly recover geometry and motion in a shared world coordinate system.
St4RTrack~\cite{feng2025st4rtrack} and V-DPM~\cite{sucar2026vdpm}
extend pointmaps to dynamic scenes, while Trace Anything~\cite{liu2026traceanything} and
OmniX~\cite{jiang2026omnix} represent dense motion as trajectory fields.
D4RT~\cite{zhang2026d4rt} and 4RC~\cite{luo20264rc}
enable flexible spatiotemporal querying;
Any4D~\cite{karhade2026any4d} and
Track4World~\cite{lu2026track4world} further advance joint
geometry estimation and world-space tracking.
Complementary data efforts, including
Stereo4D~\cite{jin2025stereo4d} and Syn4D~\cite{jiang2026syn4d},
provide real-world and synthetic motion supervision, respectively.
Concurrent to our work, SM4RT~\cite{lin2026sm4rt} introduces
structured motion bases, and ARROW~\cite{fradlin2026arrow}
unifies reconstruction and tracking from arbitrary image sets. UniQuery4R~\cite{chen2026uniquery4r} jointly predicts correspondence,
geometry, and scene flow through query-conditioned decoding of
shared video features.
Point4D~\cite{jeon2026point4d} enables long-range 3D tracking by
re-querying predicted 3D endpoints across overlapping video chunks.
These efforts primarily advance representations, architectures,
and dataset construction.
We instead investigate how real-world supervision should contribute
to training as the model's learning needs evolve, introducing
closed-loop selective transfer to improve target 4D capabilities.

\noindent\textbf{Data selection and mixture.} Adaptive data mixtures significantly improve large language model pretraining. Prior works estimate mixtures via small proxy models (DoReMi~\cite{xie2023doremi}, RegMix~\cite{liu2025regmix}), gradient relationships (DoGE~\cite{fan2023doge}, PiKE~\cite{li2025pike}), or online bandit and RL policies driven by loss and gradient feedback (ODM~\cite{albalak2023odm}, AC-ODM~\cite{ma2026acodm}, HDS~\cite{dang2026hds}). Yet, adaptive data selection for 4D foundation models remains unexplored. We pioneer capability-driven data adaptation for feed-forward 4D reconstruction and tracking by using target-task validation performance directly as a reward, eliminating the need for proxy models or training-loss surrogates.

\section{Method}
\label{sec:method}

Our goal is to improve a feed-forward model's real-world 4D capabilities by
selectively transferring geometry and motion supervision from real videos.
As illustrated in Fig.~\ref{fig:method_overview}, SIFT-4D combines
motion-guided supervision selection with validation-driven feedback control:
the former identifies useful motion supervision, while the latter adjusts
the contribution of real data.
We first describe our feed-forward model and its training objective,
then introduce GMOS-guided gating and displacement supervision, followed by
closed-loop control of the loss weight assigned to real-world video clips.

\subsection{Feed-Forward 4D Model}
\label{sec:ff_model}

SIFT-4D acts directly on training supervision and loss weighting, 
making it independent of the underlying encoder or motion representation. 
To demonstrate our data-centric framework, 
we build a feed-forward instantiation drawing upon V-DPM's~\cite{sucar2026vdpm}
dynamic point maps and 4RC's~\cite{luo20264rc} geometry–motion factorization. 
Importantly, the core selection and feedback mechanisms 
do not depend on these specific architectural choices.

\noindent\textbf{Geometry initialization.}
Given a video $\mathcal{V}=\{I_i\}_{i=1}^{T}$, we initialize the encoder and
geometry head from Depth Anything 3~\cite{depthanything3}. As shown in Fig.~\ref{fig:architecture},
image patches are first embedded and processed by 13 frame-wise
Transformer blocks. We then concatenate the learnable camera and time tokens with the patch tokens
before feeding into the alternating global/frame attention module.
The time token is optimized jointly with the model, yielding specific encoded IDs for each input time. 
For the geometry prediction branch, a Dual-DPT head fuses the four levels of patch features to predict depth
$\hat D_i$ and six-channel rays
$\hat{\mathbf r}_i=(\hat{\mathbf d}_i,\hat{\mathbf o}_i)$.
We recover the 3D point at pixel $\mathbf u$ in the shared world coordinate system as
\begin{equation}
    \hat{\mathbf P}_i(\mathbf u)
    = \hat{\mathbf o}_i(\mathbf u)
    + \hat D_i(\mathbf u)\hat{\mathbf d}_i(\mathbf u).
    \label{eq:point_recovery}
\end{equation}
where $\mathbf u$ denotes a pixel and $\hat{\mathbf d}_i,\hat{\mathbf o}_i\in\mathbb R^3$ are ray directions and origins in the shared world frame. Camera intrinsics and extrinsics are recovered from the ray map.

\noindent\textbf{Target time conditioned motion prediction.}
For a target query time $j$, we use its time
token $\mathbf h_j$ from the last layer of the encoder to condition a motion decoder through adaptive layer normalization (AdaLN)~\cite{peebles2023scalable}. The motion decoder is composed with two pairs of frame-wise and global self-attention
blocks, with time token conditioning on each block. 
A DPT head then fuses the decoded features and predicts the dense 3D displacement maps
$\hat{\boldsymbol\Delta}_{i\rightarrow j}$ from the source frame to the target query time.
We then compute the 3D position of source pixel $\mathbf u$ in the target frame~$j$ as
\begin{equation}
    \hat{\mathbf X}_{i\rightarrow j}(\mathbf u)
    = \hat{\mathbf P}_i(\mathbf u)
    + \hat{\boldsymbol\Delta}_{i\rightarrow j}(\mathbf u).
    \label{eq:trajectory_prediction}
\end{equation}

\noindent\textbf{Training objective.}
We supervise depth, rays, source-frame point maps, and
target-time point maps (i.e., dynamic point maps).
The per-clip training objective is:
\begin{equation}
    \mathcal L
    = \alpha_d\mathcal L_{\mathrm{depth}}
    + \mathcal L_{\mathrm{ray}}
    + \alpha_p\mathcal L_{\mathrm{pm}}
    + \alpha_m\mathcal L_{\mathrm{dpm}},
    \label{eq:base_objective}
\end{equation}
\begin{figure}[t]
\centering
\includegraphics[width=\linewidth]{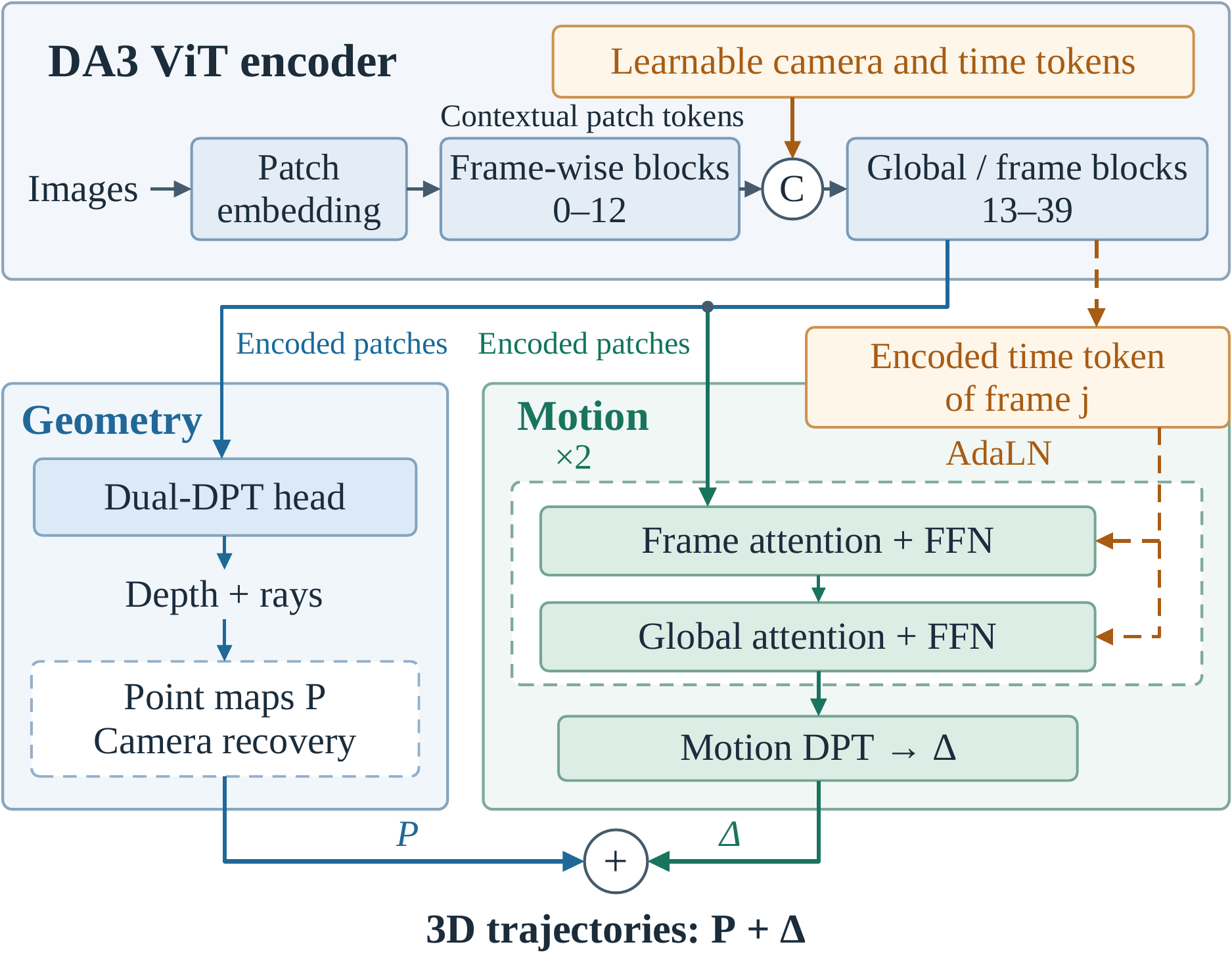}
\captionsetup{margin=5.5pt}
\caption{\textbf{Feed-forward 4D model of SIFT-4D.} We build our model upon DA3~\cite{depthanything3} initialization, 
    and apply a target-time query mechanism to decode the motion for every 3D point \mbox{in any frame to any target time step.}
}
\label{fig:architecture}
\end{figure}
where $\mathcal L_{\mathrm{depth}}$ and
$\mathcal L_{\mathrm{ray}}$ supervise the predicted depths
and ray fields, respectively.
$\mathcal L_{\mathrm{pm}}$ supervises the 3D positions of
points at their source timestamps, while
$\mathcal L_{\mathrm{dpm}}$ supervises the positions of
the same points at queried target timestamps.
Both point-map losses are defined in the shared world
coordinate system.
The coefficients $\alpha_d$, $\alpha_p$, and $\alpha_m$
balance the corresponding loss terms.
We use $L_1$ loss for depth and point map supervision for all valid depth points, and per-channel $L_1$ loss for the ray map supervision on all pixels, following DA3~\cite{depthanything3}.
We use the mean $L_2$ loss for the dynamic point map loss term:
\begin{equation}
    \mathcal L_{\mathrm{dpm}}
    = \frac{1}{|\Omega|}
    \sum_{(i,j,n)\in\Omega}
    \left\|
        \hat{\mathbf X}_{i\rightarrow j}(\mathbf u_i^n)
        - \mathbf X_j^{n}
    \right\|_2.
    \label{eq:dpc_loss}
\end{equation}
Here $\mathbf u_i^n$ is the source-frame location of track $n$, and $\Omega$
contains all valid source observations with available target 3D labels. This term jointly supervises geometry and motion without adding detachment from the point map prediction.
For real videos, we add motion-weighted displacement supervision and adaptively adjust the real-data loss weight.

\subsection{Motion-Guided Supervision Selection}
\label{sec:motion_supervision}

Real-video windows often contain abundant background geometry but few valid trajectories on moving objects. We select windows with usable object-motion supervision and strengthen the learning signal carried by those tracks.

\noindent\textbf{Identifying motion-bearing supervision.}
Stereo4D~\cite{jin2025stereo4d} lifts BootsTAP~\cite{doersch2024bootstap} trajectories into world coordinates using estimated stereo depth and camera poses. Tracking drift and depth or pose errors can introduce spurious displacement, including apparent motion on static ground and unstable tracks over water (see supplementary visualizations). Displacement magnitude alone therefore cannot reliably identify which tracks provide useful supervision for object motion.

To obtain complementary evidence, we draw on moving object segmentation
methods such as FlowSAM~\cite{xie2024flowsam},
SegAnyMo~\cite{huang2025seganymo}, and GMOS~\cite{xie2026gmos}.
These methods combine motion cues with objectness or semantic priors,
providing object-level evidence that helps distinguish moving objects
from spurious background correspondences.
We use GMOS-S, the efficient foreground-background variant of GMOS, to obtain binary masks of moving regions. We associate these masks with valid tracks to identify motion-bearing supervision.

Let $M_i(\mathbf u)\in\{0,1\}$ be the GMOS mask in frame $i$, and
$v_i^n\in\{0,1\}$ indicate a visible track observation. We define:
\begin{equation}
    m_n=\mathbf 1\!\left[
        \sum_{i=1}^{T}v_i^n M_i(\mathbf u_i^n)>0
    \right],
    \label{eq:motion_track_indicator}
\end{equation}
where $m_n=1$ marks a track associated with a moving region in at least
one valid observation.

A window may contain moving objects but provide few valid trajectories
on them. We therefore select training windows using two complementary
criteria: the extent of the detected moving regions and the proportion
of available tracks associated with these regions. Specifically, for a window $\mathcal V$ containing $T$ frames, let $\mathcal U$
denote the pixel grid and $\mathcal N_v$ the set of distinct tracks
with at least one valid observation in the window.
We reject windows with $\mathcal N_v=\varnothing$.
For the remaining windows, we compute: 
\begin{equation}
\begin{aligned}
    \rho_{\mathrm{mask}}
    &= \frac{1}{T|\mathcal U|}
       \sum_{i=1}^{T}\sum_{\mathbf u\in\mathcal U}M_i(\mathbf u),\\
    \rho_{\mathrm{track}}
    &= \frac{1}{|\mathcal N_v|}
       \sum_{n\in\mathcal N_v}m_n.
\end{aligned}
\end{equation}
Here, $\rho_{\mathrm{mask}}$ and $\rho_{\mathrm{track}}$ measure moving-region coverage and the fraction of motion-bearing tracks, respectively.

We accept a window only if both criteria hold.
\begin{equation}
    g(\mathcal V)=\mathbf 1\!\left[
        \rho_{\mathrm{mask}}\geq\tau_{\mathrm{mask}}
        \;\land\;
        \rho_{\mathrm{track}}\geq\tau_{\mathrm{track}}
    \right],
    \label{eq:motion_gate}
\end{equation}
where $\tau_{\mathrm{mask}}$ and $\tau_{\mathrm{track}}$ specify
the minimum moving-region and moving-track proportions, respectively.
We set both thresholds to $0.001$ in our experiments.
We replace rejected clips by resampling from the real data pool.

\noindent\textbf{Motion-weighted displacement supervision.}
In our preliminary experiments trained exclusively on Stereo4D using the base objective (Eq.~\ref{eq:base_objective}), both the dynamic point map (DPM) loss and all geometry-related losses steadily decrease. However, visualizing the predicted 3D trajectories reveals a notable failure mode: even for objects undergoing substantial motion, their predicted 3D positions remain nearly static across target timestamps. Despite a continuously decreasing DPM loss, the model fails to learn meaningful 3D motion.

To diagnose this discrepancy, we decompose the DPM loss. Because the predicted target-time 3D position is formed by adding the predicted displacement to the source-frame 3D position, the DPM loss can be rewritten as:
\begin{equation}
    \mathcal{L}_{\mathrm{dpm}}
    = \frac{1}{|\Omega|}
      \sum_{(i,j,n)\in\Omega}
      \left\|
          \mathbf{e}_{\mathrm{geo}}^{i,n}
          + \mathbf{e}_{\mathrm{disp}}^{i,j,n}
      \right\|_2,
    \label{eq:dpm_error_decomposition}
\end{equation}
where the target-position error comprises two components:
\begin{equation}
\begin{aligned}
    \mathbf{e}_{\mathrm{geo}}^{i,n}
    &= \hat{\mathbf{P}}_i(\mathbf{u}_i^n) - \mathbf{X}_i^n,\\
    \mathbf{e}_{\mathrm{disp}}^{i,j,n}
    &= \hat{\boldsymbol{\Delta}}_{i\rightarrow j}(\mathbf{u}_i^n)
       - \boldsymbol{\delta}_{i\rightarrow j}^n,
\end{aligned}
\end{equation}
and $\boldsymbol{\delta}_{i\rightarrow j}^n = \mathbf{X}_j^n - \mathbf{X}_i^n$ denotes the ground-truth displacement.

Because gradients are not detached from the geometry branch, $\mathcal{L}_{\mathrm{dpm}}$ jointly optimizes geometry and motion. Consequently, the loss can decrease purely through improved source-frame geometry even when displacement estimates remain inaccurate. Moreover, applying the Euclidean norm to the vector sum allows $\mathbf{e}_{\mathrm{geo}}^{i,n}$ and $\mathbf{e}_{\mathrm{disp}}^{i,j,n}$ to partially cancel out, producing a low target-position error despite large individual errors.

This coupling is particularly detrimental in real-world videos with sparse motion supervision. When static background points dominate valid trajectories, predicting zero displacement reduces $\mathcal{L}_{\mathrm{dpm}}$ on those tracks to the source-frame geometry error alone. The network can thus minimize the overall DPM loss by refining static geometry while learning virtually no motion from the sparse foreground tracks.

Effective motion learning therefore requires direct 3D displacement supervision that amplifies the contribution of moving objects. To achieve this, we introduce an explicit displacement loss weighted toward GMOS-associated moving tracks:
\begin{equation}
    \mathcal{L}_{\mathrm{disp}}
    = \frac{1}{|\Omega|}
      \sum_{(i,j,n)\in\Omega}
      w_n
      \left\|
          \hat{\boldsymbol{\Delta}}_{i\rightarrow j}(\mathbf{u}_i^n)
          - \boldsymbol{\delta}_{i\rightarrow j}^n
      \right\|_2,
    \label{eq:displacement_loss}
\end{equation}
where $w_n = 1 + (\kappa - 1)m_n$ and $\kappa > 1$ controls the relative weight on dynamic tracks (set to $\kappa = 10$ in our experiments). This formulation decouples motion supervision from source-frame geometry errors and upweights underrepresented dynamic regions. For accepted real-world videos, the overall training objective becomes:
\begin{equation}
    \mathcal{L}_{\mathrm{real}}
    = \mathcal{L}_{\mathrm{geom}}
      + \beta\alpha_m\mathcal{L}_{\mathrm{dpm}}
      + \alpha_{\Delta}\mathcal{L}_{\mathrm{disp}}.
    \label{eq:real_objective}
\end{equation}

\subsection{Reinforcement Learning for Selective Transfer}
\label{sec:feedback_control}

Motion-guided selection identifies useful supervision but does not determine its training strength. Noisy real-video labels can compromise pretrained capabilities. In our experiments, continued training on Stereo4D alone can degrade tracking performance. We therefore formulate interval-level transfer control as a Markov Decision Process (MDP), with the training model as the environment, training progress and validation errors as the state, and a shared real-data loss weight as the action.

\noindent\textbf{Reward design.}
We define the reward as a comprehensive metric over a validation set composed of real-world scenes. Specifically, on the Stereo4D validation set, we evaluate global EPE across all points and on moving points, alongside displacement EPE on moving points. To assess transfer across real-world domains, we additionally evaluate global EPE on validation subsets of Aria Digital Twin (ADT)~\cite{pan2023adt} and Panoptic Studio (PStudio)~\cite{joo2015panoptic}. The final reward combines the normalized reductions across these five error metrics between consecutive validation rounds.

Let $E_{k,q}$ denote the validation error for metric $q \in \mathcal{Q}$ at control step $k$, averaged across all validation scenes, and let $E_{0,q}$ denote the initial error prior to transfer. We define the reward $r_k$ as the weighted sum of normalized error reductions across all five metrics over the interval from step $k$ to step $k+1$.
\begin{equation}
    r_k = \sum_{q\in\mathcal{Q}} \omega_q \frac{E_{k,q} - E_{k+1,q}}{E_{0,q}},
    \label{eq:validation_reward}
\end{equation}
Here we use fixed weights $\omega_q\geq0$ to balance the target metrics. The initial error normalization keeps the scale comparable with a positive reward indicating improvement over the interval.

\noindent\textbf{State and action.}
Since the appropriate contribution of real data depends on both the
training stage and the model's evolving capabilities, we combine training progress and validation errors in the state vector at control step $k$. 
\begin{equation}
    \mathbf s_k =
    \left[
        p_k,\,
        \left\{
            \frac{E_{k,q}}{E_{0,q}}-1
        \right\}_{q\in\mathcal Q}
    \right],
    \label{eq:controller_state}
\end{equation}
where $p_k\in[0,1]$ denotes the fraction of completed training.
Each error component describes the relative improvement or
degradation of a target capability.

Given this state vector as input, we employ a single-hidden-layer MLP parameterized by $\phi$ as the policy network to predict the mean action $\mu_\phi(\mathbf{s}_k)$. To explore different strengths of real-data supervision, we sample an action from a Gaussian policy:
\begin{equation}
    a_k \sim \pi_\phi(\cdot \mid \mathbf{s}_k)
        = \mathcal{N}\!\left(
            \mu_\phi(\mathbf{s}_k), \sigma_k^2
          \right),
    \label{eq:controller_action}
\end{equation}
where $\sigma_k$ is the standard deviation controlling the exploration magnitude. We apply a cosine decay schedule to $\sigma_k$ to encourage exploration during early training stages while favoring exploitation of the learned policy in later stages.

We map the action $a_k$ to a positive real-data loss weight
\begin{equation}
    \lambda_k = \exp(a_k).
    \label{eq:real_data_weight}
\end{equation}
An action of $a_k = 0$ recovers the baseline weight $\lambda_k = 1$. Positive actions increase the contribution of real data relative to the default training mixture, while negative actions reduce it.

Because validation summarizes multiple model updates, we hold $\lambda_k$ fixed for $K$ updates and assign the resulting improvement to that interval's action. Let $\mathcal B_b$ and $\mathcal B_r$ denote original-mixture and accepted real-video clips. We normalize the weighted batch objective by the sum of the clip weights.
\begin{equation}
    \mathcal{L}_{\mathrm{train}}^{(k)}
    =
    \frac{
        \sum_{v\in\mathcal{B}_b}\mathcal{L}_{\mathrm{base}}(v)
        +
        \lambda_k
        \sum_{v\in\mathcal{B}_r}\mathcal{L}_{\mathrm{real}}(v)
    }{
        |\mathcal{B}_b|+\lambda_k|\mathcal{B}_r|
    },
    \label{eq:controlled_objective}
\end{equation}
where $\mathcal{L}_{\mathrm{base}}$ denotes the per-clip
training objective defined in Eq.~\ref{eq:base_objective}
of Sec.~\ref{sec:ff_model}, which supervises depth, ray fields,
source-frame point maps, and target-time dynamic point maps.
For real-video clips, $\mathcal{L}_{\mathrm{real}}$ augments
this objective with the motion-weighted displacement loss
introduced in Sec.~\ref{sec:motion_supervision}.
The shared weight $\lambda_k$ therefore adjusts the contribution
of the complete real-video objective, including both geometry
and motion supervision. Additional details and hyperparameters for the state and action definitions are provided in the supplementary material.

\begin{table*}[t]
\centering
\caption{\textbf{World-coordinate tracking on the WorldTrack~\cite{feng2025st4rtrack} benchmark.}
We report APD (\%) $\uparrow$ and EPE $\downarrow$ as All / Dynamic
under global median-scale alignment over 64 frames.
\SIFTrank{1}{Red}, \SIFTrank{2}{orange}, and \SIFTrank{3}{yellow}
indicate the first-, second-, and third-best results for each metric, respectively.
Our method achieves the best macro-average APD and EPE
for both all points and dynamic points among the compared methods.
OpenD4RT~\cite{opend4rt2026} is an unofficial reimplementation
of D4RT~\cite{zhang2026d4rt}.
}
\label{tab:worldtrack}
\begingroup
\footnotesize
\setlength{\tabcolsep}{1.9pt}
\renewcommand{\arraystretch}{1.24}
\setlength{\aboverulesep}{1.7pt}
\setlength{\belowrulesep}{1.7pt}
% Center both splits independently so every slash and decimal stays aligned.
\newcommand{\wtpair}[3]{\makebox[#1][c]{#2}\kern.8pt/\kern.8pt\makebox[#1][c]{#3}}
\newcommand{\wtapd}[2]{\wtpair{2.40em}{#1}{#2}}
\newcommand{\wtepe}[2]{\wtpair{2.90em}{#1}{#2}}
\resizebox{\textwidth}{!}{%
\begin{tabular}{@{}l|cc|cc|cc|cc|cc@{}}
\toprule
Task & \multicolumn{10}{c}{\textbf{World-Coordinate Tracking}} \\
\midrule
Dataset & \multicolumn{2}{c|}{\textbf{ADT}} & \multicolumn{2}{c|}{\textbf{DS}}
        & \multicolumn{2}{c|}{\textbf{PO}} & \multicolumn{2}{c|}{\textbf{PStudio}}
        & \multicolumn{2}{c}{\textbf{Macro Average}} \\
\midrule
Model & APD $\uparrow$ & EPE $\downarrow$ & APD $\uparrow$ & EPE $\downarrow$ & APD $\uparrow$ & EPE $\downarrow$ & APD $\uparrow$ & EPE $\downarrow$ & APD $\uparrow$ & EPE $\downarrow$ \\
\midrule
St4RTrack~\cite{feng2025st4rtrack}
 & \wtapd{73.03}{78.01}
 & \wtepe{0.2946}{0.2131}
 & \wtapd{74.34}{76.82}
 & \wtepe{0.2605}{\rank{3}{0.2061}}
 & \wtapd{67.34}{72.04}
 & \wtepe{0.3169}{\rank{3}{0.2466}}
 & \wtapd{70.67}{70.67}
 & \wtepe{0.2489}{0.2489}
 & \wtapd{71.35}{74.38}
 & \wtepe{0.2802}{\rank{3}{0.2287}} \\
TraceAnything~\cite{liu2026traceanything}
 & \wtapd{75.69}{72.80}
 & \wtepe{0.2511}{0.2669}
 & \wtapd{60.46}{61.15}
 & \wtepe{0.5771}{0.4610}
 & \wtapd{39.80}{47.38}
 & \wtepe{1.0589}{0.7497}
 & \wtapd{71.41}{71.41}
 & \wtepe{0.2722}{0.2722}
 & \wtapd{61.84}{63.19}
 & \wtepe{0.5399}{0.4375} \\
Any4D~\cite{karhade2026any4d}
 & \wtapd{59.41}{70.26}
 & \wtepe{0.4009}{0.2764}
 & \wtapd{75.43}{69.00}
 & \wtepe{0.2458}{0.3215}
 & \wtapd{65.87}{67.01}
 & \wtepe{0.3732}{0.4080}
 & \wtapd{63.84}{63.84}
 & \wtepe{0.3010}{0.3010}
 & \wtapd{66.14}{67.53}
 & \wtepe{0.3302}{0.3267} \\
V-DPM~\cite{sucar2026vdpm}
 & \wtapd{\rank{3}{85.85}}{73.91}
 & \wtepe{\rank{3}{0.1675}}{0.2716}
 & \wtapd{73.58}{\rank{3}{77.32}}
 & \wtepe{0.2600}{0.2245}
 & \wtapd{\rank{1}{80.53}}{\rank{1}{82.21}}
 & \wtepe{\rank{1}{0.1950}}{\rank{1}{0.1796}}
 & \wtapd{\rank{2}{77.69}}{\rank{2}{77.69}}
 & \wtepe{\rank{2}{0.1869}}{\rank{2}{0.1869}}
 & \wtapd{\rank{3}{79.41}}{\rank{2}{77.78}}
 & \wtepe{\rank{2}{0.2023}}{\rank{2}{0.2156}} \\
4RC~\cite{luo20264rc}
 & \wtapd{84.51}{72.15}
 & \wtepe{0.1753}{0.2782}
 & \wtapd{\rank{2}{82.78}}{73.16}
 & \wtepe{\rank{2}{0.1900}}{0.2944}
 & \wtapd{\rank{2}{80.10}}{\rank{3}{76.02}}
 & \wtepe{\rank{3}{0.2698}}{0.3622}
 & \wtapd{68.87}{68.87}
 & \wtepe{0.2602}{0.2602}
 & \wtapd{79.06}{72.55}
 & \wtepe{0.2238}{0.2987} \\
OpenD4RT~\cite{opend4rt2026}
 & \wtapd{72.20}{73.25}
 & \wtepe{0.2758}{0.3199}
 & \wtapd{76.68}{\rank{2}{82.06}}
 & \wtepe{0.2431}{\rank{2}{0.1840}}
 & \wtapd{67.99}{74.25}
 & \wtepe{0.3177}{0.2592}
 & \wtapd{\rank{1}{79.59}}{\rank{1}{79.59}}
 & \wtepe{\rank{1}{0.1754}}{\rank{1}{0.1754}}
 & \wtapd{74.12}{\rank{3}{77.29}}
 & \wtepe{0.2530}{0.2346} \\
OmniX~\cite{jiang2026omnix}
 & \wtapd{\rank{1}{92.13}}{\rank{3}{79.78}}
 & \wtepe{\rank{1}{0.0945}}{\rank{3}{0.1912}}
 & \wtapd{\rank{3}{79.30}}{70.65}
 & \wtepe{\rank{3}{0.2233}}{0.3299}
 & \wtapd{76.40}{73.35}
 & \wtepe{0.3003}{0.3809}
 & \wtapd{\rank{3}{76.29}}{\rank{3}{76.29}}
 & \wtepe{\rank{3}{0.2085}}{\rank{3}{0.2085}}
 & \wtapd{\rank{2}{81.03}}{75.02}
 & \wtepe{\rank{3}{0.2067}}{0.2776} \\
Track4World~\cite{lu2026track4world}
 & \wtapd{79.19}{\rank{1}{88.30}}
 & \wtepe{0.2217}{\rank{1}{0.1085}}
 & \wtapd{72.14}{67.07}
 & \wtepe{0.2749}{0.3265}
 & \wtapd{56.75}{59.26}
 & \wtepe{0.4735}{0.4468}
 & \wtapd{65.24}{65.24}
 & \wtepe{0.2957}{0.2957}
 & \wtapd{68.33}{69.97}
 & \wtepe{0.3165}{0.2944} \\
\midrule
\textbf{SIFT-4D (Ours)}
 & \wtapd{\rank{2}{90.69}}{\rank{2}{82.93}}
 & \wtepe{\rank{2}{0.1114}}{\rank{2}{0.1557}}
 & \wtapd{\rank{1}{85.60}}{\rank{1}{82.63}}
 & \wtepe{\rank{1}{0.1575}}{\rank{1}{0.1712}}
 & \wtapd{\rank{3}{78.95}}{\rank{2}{79.81}}
 & \wtepe{\rank{2}{0.2027}}{\rank{2}{0.1919}}
 & \wtapd{70.72}{70.72}
 & \wtepe{0.2401}{0.2401}
 & \wtapd{\rank{1}{81.49}}{\rank{1}{79.02}}
 & \wtepe{\rank{1}{0.1779}}{\rank{1}{0.1897}} \\
\bottomrule
\end{tabular}%
}
\endgroup
\end{table*}

\noindent\textbf{Policy optimization.}
After $K$ model updates, we evaluate the updated model and
compute $r_k$ using Eq.~\ref{eq:validation_reward}.
We optimize the policy network using policy gradient with baseline:
\begin{equation}
    \mathcal L_{\pi}^{(k)}
    =
    -(r_k-b_k)\,
    \log\pi_\phi(a_k\mid\mathbf s_k),
    \label{eq:policy_update}
\end{equation}
where $b_k$ is an exponential moving average of rewards from
previous intervals, serving as the baseline for reducing the variance. The updated policy uses the latest validation errors to predict the real-data weight for the next training interval.

\section{Experiment}
\label{sec:experiments}

\subsection{Implementation Details}
\label{sec:implementation}

\noindent\textbf{Training details.} Initialized from Depth Anything 3~\cite{depthanything3}, we first pretrain the model across six data domains: Dynamic Replica~\cite{karaev2023dynamicstereo}, PointOdyssey~\cite{zheng2023pointodyssey}, two Kubric-based datasets~\cite{greff2022kubric} with dense and sparse tracking supervision, ScanNet++~\cite{yeshwanth2023scannetpp}, and BlendedMVS~\cite{yao2020blendedmvs}, using relative sampling weights of $10{:}47{:}14{:}14{:}8{:}7$. We then incorporate Stereo4D~\cite{jin2025stereo4d} for selective transfer while retaining the original training mixture. During this stage, the sampler assigns nominal weights of 70\% to the original domains and 30\% to Stereo4D, while the controller dynamically adjusts the loss contribution of accepted Stereo4D windows. Each training clip consists of 2 to 18 temporally ordered input views and one sampled target timestamp, with aspect ratios sampled uniformly from $[0.5, 2.0]$. All experiments are conducted on 8 NVIDIA H100 GPUs using BF16 mixed precision and DeepSpeed ZeRO Stage 2. The pretraining and transfer stages take approximately 5 and 3 days, respectively. During transfer, we optimize the model with AdamW using a peak learning rate of $5\times10^{-6}$ and a cosine decay schedule down to zero. Additional implementation details are provided in the supplementary material.

\begingroup\spaceskip=2.5pt plus 1.75pt minus .83pt\relax
\noindent\textbf{Stereo4D benchmark.}
Existing world-coordinate tracking benchmarks offer limited coverage of diverse real-world scenes. For instance, WorldTrack~\cite{feng2025st4rtrack} comprises Dynamic Replica (DS)~\cite{karaev2023dynamicstereo}, PointOdyssey (PO)~\cite{zheng2023pointodyssey}, Aria Digital Twin (ADT)~\cite{pan2023adt}, and Panoptic Studio (PStudio)~\cite{joo2015panoptic}. While DS and PO consist of synthetic test scenes whose training splits are used for pretraining, ADT and PStudio feature real-world recordings with narrow environmental and motion diversity: ADT evaluation sequences are limited to indoor egocentric videos with minimal object motion, whereas PStudio evaluates foreground trajectories captured indoors using stationary cameras. Consequently, all of these real-world subsets lack outdoor environments and offer limited variation in both object motion and camera motion.

\endgroup
To evaluate object motion in real-world videos,
we construct a motion-focused benchmark from the official Stereo4D
test split~\cite{jin2025stereo4d}, consisting of 50 scenes with
24 consecutive frames each. The clips capture people, animals, and vehicles
in indoor and outdoor scenes, covering both rigid and non-rigid motion
over a wide range of displacements. We retain the ground-truth
3D trajectories provided by Stereo4D and initialize the same query points
in the first frame for all methods.

Following TAPVid-3D~\cite{koppula2024tapvid3d} and
WorldTrack~\cite{feng2025st4rtrack}, we report 3D end-point error (EPE)
and average percentage of points within distance thresholds (APD)
for all valid tracks and the dynamic subset after global median-scale
alignment. For track $n$ at time $t$, the 3D position error is
$e_{t,n}=\lVert\widehat{\mathbf X}_t^n-\mathbf X_t^n\rVert_2$,
where $\widehat{\mathbf X}_t^n$ and $\mathbf X_t^n$ are the aligned
prediction and ground truth, respectively. Let $\Omega$ denote the valid
$(t,n)$ pairs in each set and $\mathcal T=\{0.1,0.3,0.5,1.0\}$~m
the fixed APD thresholds.
\begin{equation}
\begin{aligned}
\operatorname{EPE}
&=\frac{1}{|\Omega|}
  \sum_{(t,n)\in\Omega}e_{t,n},\\
\operatorname{APD}
&=\frac{100}{|\mathcal T|\,|\Omega|}
  \sum_{\delta\in\mathcal T}
  \sum_{(t,n)\in\Omega}
  \mathbf{1}[e_{t,n}\leq\delta].
\end{aligned}
\label{eq:supp_tracking_metrics}
\end{equation}

To explicitly disentangle motion accuracy from absolute localization,
we additionally report \emph{displacement EPE} on dynamic tracks.
Let $\widehat{\boldsymbol\Delta}_t^n
=\widehat{\mathbf X}_t^n-\widehat{\mathbf X}_0^n$
and $\boldsymbol\Delta_t^n=\mathbf X_t^n-\mathbf X_0^n$ denote the
predicted and ground-truth 3D displacements relative to the first
frame, respectively. The displacement EPE is then given by
\begin{equation}
\operatorname{Disp.\ EPE}
=\frac{1}{|\Omega_{\Delta}|}
  \sum_{(t,n)\in\Omega_{\Delta}}
  \left\|
  \widehat{\boldsymbol\Delta}_t^n-\boldsymbol\Delta_t^n
  \right\|_2,
\label{eq:supp_displacement_epe}
\end{equation}
where $\Omega_{\Delta}$ contains only dynamic-track observations
$(t,n)$ with $t>0$ and valid ground-truth positions at both $0$ and $t$. We will release the benchmark specifications, annotations, and evaluation code. Further details on benchmark
construction are provided in the supplement.

\begin{table}[t]
\centering
\caption{\textbf{World-coordinate tracking on Stereo4D.}
Evaluation uses 50 test windows (24 frames each) with global
median-scale alignment. APD (\%)$\uparrow$/EPE$\downarrow$:
position accuracy; Disp.$\downarrow$: dynamic-track displacement EPE.
Best results are bold.}
\label{tab:stereo4d}
\begingroup
\resulttablefont
\setlength{\tabcolsep}{1.6pt}
\renewcommand{\arraystretch}{1.11}
\setlength{\aboverulesep}{1.7pt}
\setlength{\belowrulesep}{1.7pt}
\begin{tabular*}{\linewidth}{@{\extracolsep{\fill}}l*{5}{c}@{}}
\toprule
 & \multicolumn{2}{c}{\textbf{All}} & \multicolumn{3}{c}{\textbf{Dynamic}} \\
\cmidrule(lr){2-3}\cmidrule(l){4-6}
Method & APD$\uparrow$ & EPE$\downarrow$ & APD$\uparrow$ & EPE$\downarrow$ & Disp.$\downarrow$ \\
\midrule
St4RTrack~\cite{feng2025st4rtrack} & 29.28 & \rank{3}{1.3517} & 33.03 & 1.0054 & 0.3928 \\
TraceAnything~\cite{liu2026traceanything} & 24.85 & 1.7809 & 29.25 & 1.5257 & 0.2620 \\
Any4D~\cite{karhade2026any4d} & 29.59 & 1.7149 & \rank{3}{37.22} & \rank{2}{0.9082} & 0.1801 \\
V-DPM~\cite{sucar2026vdpm} & 33.70 & 1.4554 & 36.70 & 1.0293 & 0.1714 \\
4RC~\cite{luo20264rc} & \rank{3}{34.73} & \rank{2}{1.2060} & 37.06 & 0.9659 & \rank{2}{0.1486} \\
OpenD4RT~\cite{opend4rt2026} & 27.13 & 1.5721 & 35.37 & 1.0063 & 0.1984 \\
OmniX~\cite{jiang2026omnix} & 32.53 & 1.5195 & 36.53 & 0.9840 & \rank{3}{0.1500} \\
Track4World~\cite{lu2026track4world} & \rank{2}{37.47} & 1.5042 & \rank{2}{40.39} & \rank{3}{0.9083} & 0.2830 \\
\midrule
\textbf{SIFT-4D (Ours)} & \rank{1}{\textbf{60.94}} & \rank{1}{\textbf{0.6324}} & \rank{1}{\textbf{63.24}} & \rank{1}{\textbf{0.4522}} & \rank{1}{\textbf{0.0913}} \\
\bottomrule
\end{tabular*}
\endgroup
\end{table}

\begin{figure*}[t]
% Keep the original figure number when the two floats change places.
\renewcommand{\thefigure}{\number\numexpr\value{figure}+1\relax}
\centering
\includegraphics[width=\textwidth]{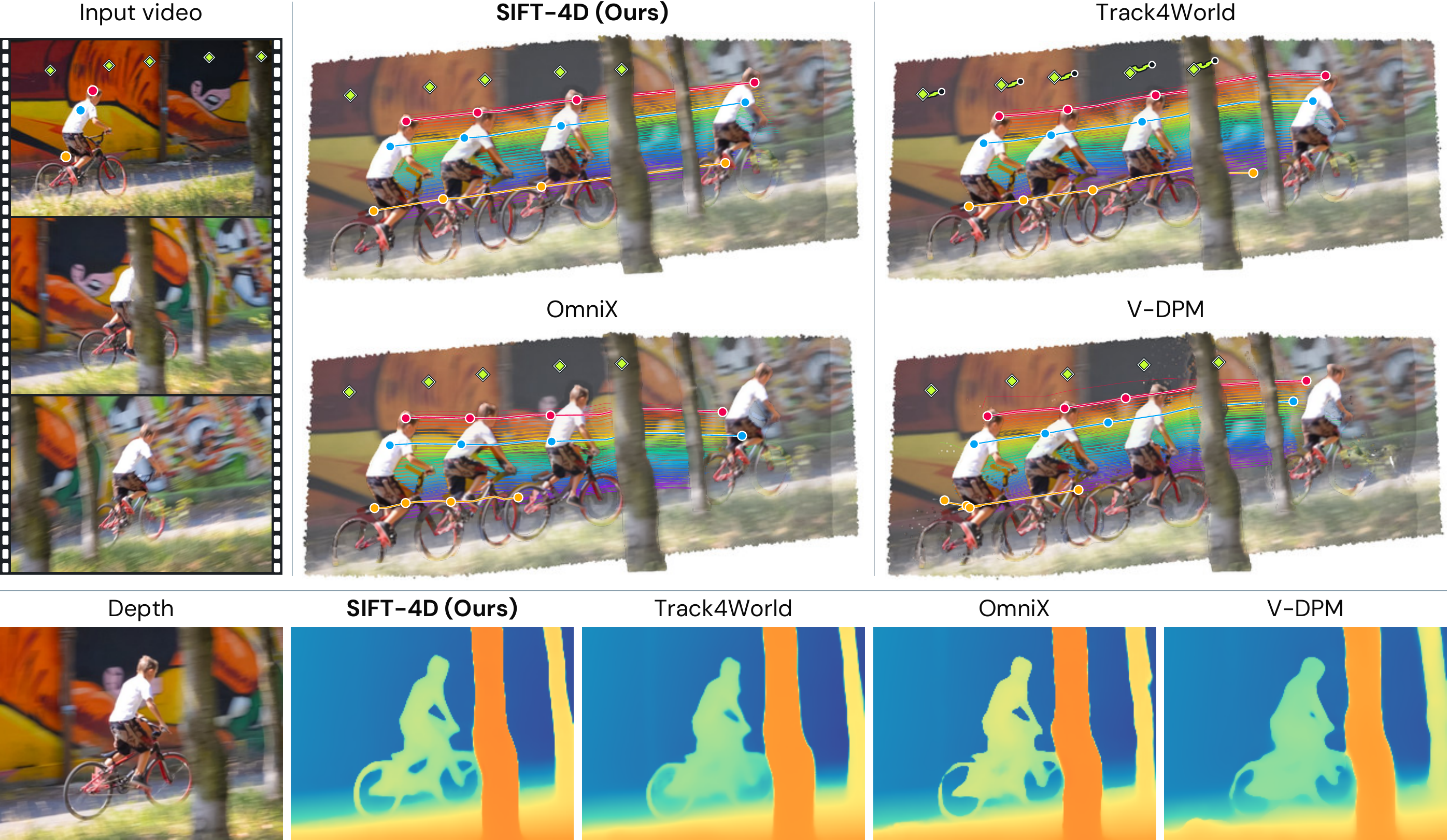}
\caption{\textbf{4D reconstruction and tracking comparison on challenging real-world videos.} On a challenging occluded scene from DAVIS~\cite{ponttuset2017davis}, SIFT-4D maintains accurate 3D tracks on both the rider and bicycle as they pass behind the trees. In contrast, Track4World, OmniX, and V-DPM all lose track following the occlusion, with Track4World additionally suffering from drift on static background regions. The depth comparison in the bottom row further highlights that our method preserves finer geometric details and sharper object boundaries.}
\label{fig:bmx_trees}
\end{figure*}

\begin{table*}[t]
\centering
\caption{\textbf{Camera pose estimation and reconstruction
on static scenes.}
Pose reports Recall@3$^\circ$ / Recall@5$^\circ$ (\%)$\uparrow$.
Rec.\ reports DTU Overall distance (mm)$\downarrow$ and
F-score (\%)$\uparrow$ for the other reconstruction datasets.
ScanNet++ denotes the DSLR split; DTU64 is evaluated only for pose.
\GeoRank{1}{Red}, \GeoRank{2}{orange}, and \GeoRank{3}{yellow}
indicate the top three results.}
\label{tab:static_geometry}
\begingroup
\resulttablefont
\setlength{\tabcolsep}{2.5pt}
\renewcommand{\arraystretch}{1.12}
\setlength{\aboverulesep}{1.7pt}
\setlength{\belowrulesep}{1.7pt}
\begin{tabular*}{\linewidth}{@{\extracolsep{\fill}}l*{11}{c}@{}}
\toprule
& \multicolumn{2}{c}{HiRoom} & \multicolumn{2}{c}{ETH3D} & \multicolumn{2}{c}{DTU}
& \multicolumn{2}{c}{7Scenes} & \multicolumn{2}{c}{ScanNet++} & DTU64\\
\cmidrule(lr){2-3}\cmidrule(lr){4-5}\cmidrule(lr){6-7}\cmidrule(lr){8-9}\cmidrule(lr){10-11}\cmidrule(l){12-12}
Method & Pose & Rec. & Pose & Rec. & Pose & Rec. & Pose & Rec. & Pose & Rec. & Pose\\
\midrule
VGGT-$\Omega$~\cite{wang2026vggtomega} & \pairval{\rank{2}{96.20}}{\rank{2}{98.65}} & \rank{1}{91.84} & \pairval{\rank{2}{72.08}}{\rank{1}{88.98}} & \rank{2}{77.16} & \pairval{\rank{3}{99.95}}{\rank{1}{100.00}} & 5.406 & \pairval{\rank{1}{78.72}}{\rank{1}{89.57}} & \rank{1}{60.19} & \pairval{64.50}{84.25} & 62.77 & \pairval{78.50}{82.38} \\
VGGT~\cite{wang2025vggt} & \pairval{70.70}{83.47} & 55.07 & \pairval{42.39}{62.32} & 63.88 & \pairval{\rank{2}{99.99}}{\rank{1}{100.00}} & \rank{3}{1.885} & \pairval{35.60}{60.01} & 46.48 & \pairval{32.02}{56.41} & 43.71 & \pairval{82.51}{82.89} \\
$\pi^3$~\cite{wang2026pi3} & \pairval{92.26}{96.64} & 75.98 & \pairval{52.39}{71.75} & 73.84 & \pairval{94.65}{\rank{2}{99.22}} & 3.007 & \pairval{\rank{3}{42.96}}{\rank{2}{69.58}} & 41.48 & \pairval{\rank{1}{94.68}}{\rank{1}{97.87}} & \rank{1}{87.54} & \pairval{86.08}{95.43} \\
DA3~\cite{depthanything3} & \pairval{90.92}{95.03} & 85.22 & \pairval{\rank{1}{73.36}}{\rank{2}{87.20}} & \rank{1}{79.75} & \pairval{99.91}{\rank{1}{100.00}} & \rank{2}{1.783} & \pairval{\rank{2}{44.58}}{\rank{3}{69.33}} & 50.79 & \pairval{55.04}{71.98} & 56.55 & \pairval{\rank{2}{99.49}}{\rank{2}{99.92}} \\
\midrule
V-DPM~\cite{sucar2026vdpm} & \pairval{68.85}{85.70} & 45.98 & \pairval{32.31}{52.20} & 58.12 & \pairval{95.14}{\rank{3}{99.12}} & 3.055 & \pairval{39.82}{65.00} & 51.63 & \pairval{73.24}{83.51} & \rank{3}{70.82} & \pairval{88.69}{97.92} \\
4RC~\cite{luo20264rc} & \pairval{\rank{1}{97.49}}{\rank{1}{99.50}} & \rank{2}{88.54} & \pairval{\rank{3}{70.13}}{84.53} & \rank{3}{75.21} & \pairval{86.15}{96.49} & 4.210 & \pairval{42.80}{66.97} & \rank{3}{52.15} & \pairval{\rank{2}{92.05}}{\rank{2}{96.86}} & \rank{2}{74.91} & \pairval{\rank{3}{89.30}}{98.01} \\
OmniX~\cite{jiang2026omnix} & \pairval{91.46}{97.81} & 23.94 & \pairval{53.47}{77.55} & 63.65 & \pairval{83.99}{97.82} & 4.769 & \pairval{42.17}{67.31} & 45.90 & \pairval{50.00}{71.12} & 41.61 & \pairval{85.63}{\rank{3}{98.24}} \\
\midrule
\ours & \pairval{\rank{3}{95.71}}{\rank{3}{98.26}} & \rank{3}{85.45} & \pairval{69.81}{\rank{3}{85.23}} & 73.74 & \pairval{\rank{1}{100.00}}{\rank{1}{100.00}} & \rank{1}{1.604} & \pairval{42.57}{67.02} & \rank{2}{53.13} & \pairval{\rank{3}{86.22}}{\rank{3}{94.37}} & 64.11 & \pairval{\rank{1}{100.00}}{\rank{1}{100.00}} \\
\bottomrule
\end{tabular*}
\endgroup
\end{table*}

\subsection{Comparison with State-of-the-Art Methods}
\label{sec:sota_comparison}

\paragraph{World-coordinate tracking.} We evaluate world-coordinate point tracking on WorldTrack~\cite{feng2025st4rtrack}, covering the ADT, DS, PO, and PStudio datasets. Following standard protocol, we report average percentage of points within distance thresholds (APD) and End-Point Error (EPE) for both all points and dynamic points over 64-frame sequences under global median-scale alignment. As shown in Table~\ref{tab:worldtrack}, SIFT-4D achieves state-of-the-art macro-average performance across all four metrics, attaining APD scores of 81.49\% and 79.02\%, alongside EPE values of 0.1779 and 0.1897 for all and dynamic points, respectively.  

To further assess real-world generalization, we evaluate tracking performance on 50 test windows from Stereo4D, each spanning 24 frames. Beyond position-based APD and EPE, we measure displacement EPE on dynamic tracks to explicitly evaluate motion accuracy. As reported in Table~\ref{tab:stereo4d}, SIFT-4D consistently outperforms all competing methods across all five metrics. Furthermore, relative to the best competing results for each error metric, SIFT-4D reduces all-point EPE by 47.6\%, dynamic-point EPE by 50.2\%, and displacement EPE by 38.6\%. These reductions show that selective transfer improves both the localization of individual 3D points and the estimation of their motion across frames in real-world videos.

\paragraph{Qualitative comparisons on challenging real-world videos.}
Frequent occlusions make 4D reconstruction and tracking in real-world videos particularly challenging when both the camera and the tracked objects move rapidly.
Models trained solely on synthetic data often struggle to separate camera motion from object motion and recover point tracks after occlusion.
Figure~\ref{fig:bmx_trees} shows the \emph{BMX-Trees} sequence from DAVIS~\cite{ponttuset2017davis}, where the camera pans to follow a cyclist passing behind trees.
In a fixed 3D view, red, blue, and orange circles trace points on the rider's head, shirt, and bicycle saddle, respectively, while green diamonds mark the endpoints of five background tracks.
Despite the camera motion, SIFT-4D keeps these background points nearly stationary in world coordinates and maintains all three foreground tracks across occlusions.
In contrast, Track4World exhibits background drift and loses track of the saddle, OmniX's blue point slips toward the saddle, and V-DPM's tracks lag behind the moving rider.
Our depth map (bottom row) also resolves the wheel contours and the opening between the frame tubes more clearly.
More video results for 4D reconstruction and tracking comparisons can be found on the project page.

\begin{figure*}[t]
% Keep the original figure number when the two floats change places.
\renewcommand{\thefigure}{\number\numexpr\value{figure}-1\relax}
\centering
\includegraphics[width=0.77\linewidth]{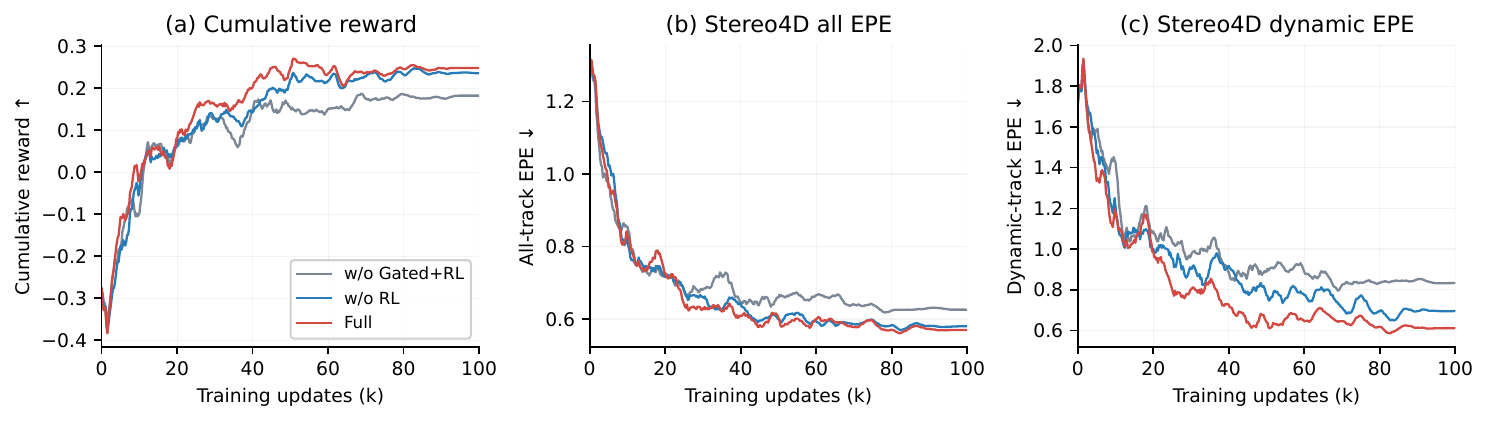}
\caption{\textbf{Ablation study on real-data transfer.}
    Cumulative validation reward and Stereo4D validation EPE
    throughout training. Our full method achieves higher cumulative reward with 
    much lower dynamic end-point-error.}
\label{fig:ablation_curves}
\end{figure*}
\paragraph{Camera pose estimation in dynamic scenes.} We evaluate dynamic camera pose estimation on DyCheck, Sintel, and TUM using Recall@3$^\circ$ and Recall@5$^\circ$. As shown in Table~\ref{tab:dynamic_pose}, SIFT-4D achieves the best performance on DyCheck, reaching 77.78\% and 90.79\%, which improves upon VGGT-$\Omega$~\cite{wang2026vggtomega} by 5.72 and 5.71 percentage points, respectively. These results demonstrate competitive camera pose estimation in real-world dynamic scenes. Although VGGT-$\Omega$~\cite{wang2026vggtomega} is trained on more than 10 times as many datasets, SIFT-4D achieves higher pose recall on several real-world benchmarks.

\paragraph{Camera pose estimation and reconstruction in static scenes.} We additionally evaluate static-scene geometry across HiRoom, ETH3D, DTU, 7Scenes, ScanNet++, and DTU64. Table~\ref{tab:static_geometry} reports camera pose recall and unposed reconstruction quality, quantified by Overall distance on DTU and F-score on the remaining datasets. SIFT-4D achieves the best DTU Overall distance of 1.604~mm, outperforming DA3~\cite{depthanything3} by 10.0\%. These results show that SIFT-4D preserves static-scene geometry while tracking dynamic points in world coordinates.
% Place Tables 4 and 5 at the top of adjacent columns.
\setcounter{topnumber}{1}
\begin{table}[t]
\centering
\caption{\textbf{Dynamic-scene camera pose estimation.}
Recall@3$^\circ$/5$^\circ$ (\%)$\uparrow$.
\GeoRank{1}{Red}/\GeoRank{2}{orange}/\GeoRank{3}{yellow}:
top three.}
\label{tab:dynamic_pose}
\begingroup
\resulttablefont
\setlength{\tabcolsep}{1.6pt}
\renewcommand{\arraystretch}{1.11}
\setlength{\aboverulesep}{1.4pt}
\setlength{\belowrulesep}{1.4pt}
\begin{tabular*}{\linewidth}{@{\extracolsep{\fill}}lccc@{}}
\toprule
Method & DyCheck & Sintel & TUM\\
\midrule
VGGT-$\Omega$~\cite{wang2026vggtomega} & \pairval{\rank{2}{72.06}}{\rank{2}{85.08}} & \pairval{\rank{1}{49.52}}{\rank{1}{73.65}} & \pairval{\rank{1}{61.39}}{\rank{1}{74.17}} \\
VGGT~\cite{wang2025vggt} & \pairval{21.27}{37.14} & \pairval{29.68}{\rank{3}{46.83}} & \pairval{38.06}{56.67} \\
$\pi^3$~\cite{wang2026pi3} & \pairval{38.73}{55.87} & \pairval{\rank{3}{29.84}}{44.29} & \pairval{37.22}{53.89} \\
DA3~\cite{depthanything3} & \pairval{\rank{3}{71.75}}{\rank{2}{85.08}} & \pairval{22.38}{42.06} & \pairval{42.22}{55.28} \\
\midrule
V-DPM~\cite{sucar2026vdpm} & \pairval{18.73}{38.73} & \pairval{20.48}{38.89} & \pairval{22.78}{43.06} \\
4RC~\cite{luo20264rc} & \pairval{55.24}{73.02} & \pairval{28.10}{38.89} & \pairval{\rank{2}{48.89}}{\rank{2}{63.06}} \\
OpenD4RT~\cite{zhang2026d4rt,opend4rt2026} & \pairval{0.95}{1.27} & \pairval{1.90}{7.62} & \pairval{0.28}{4.44} \\
OmniX~\cite{jiang2026omnix} & \pairval{57.14}{\rank{3}{74.92}} & \pairval{\rank{2}{38.89}}{\rank{2}{56.51}} & \pairval{\rank{3}{45.28}}{\rank{3}{60.28}} \\
\midrule
\ours & \pairval{\rank{1}{77.78}}{\rank{1}{90.79}} & \pairval{\rank{3}{29.84}}{42.06} & \pairval{\rank{3}{45.28}}{\rank{3}{60.28}} \\
\bottomrule
\end{tabular*}
\endgroup
\end{table}

\begin{table}[t]
\centering
\caption{\textbf{Ablation study on Stereo4D.}
Pretrained denotes the model before transfer.
The w/o Gated+RL variant removes gating, displacement loss
reweighting, and RL; w/o RL retains gating and reweighting.
APD (\%)$\uparrow$, EPE$\downarrow$, and dynamic-track
displacement EPE (Disp.)$\downarrow$. Best results are bolded.}
\label{tab:ablation_stereo4d}
\begingroup
\resulttablefont
\setlength{\tabcolsep}{1.6pt}
\renewcommand{\arraystretch}{1.226}
\setlength{\aboverulesep}{1.39pt}
\setlength{\belowrulesep}{1.39pt}
\begin{tabular*}{\linewidth}{@{\extracolsep{\fill}}l*{5}{c}@{}}
\toprule
 & \multicolumn{2}{c}{\textbf{All}} & \multicolumn{3}{c}{\textbf{Dynamic}} \\
\cmidrule(lr){2-3}\cmidrule(l){4-6}
Variant & APD$\uparrow$ & EPE$\downarrow$ & APD$\uparrow$ & EPE$\downarrow$ & Disp.$\downarrow$ \\
\midrule
Pretrained & 37.68 & 1.2194 & 36.95 & 0.9647 & 0.1640 \\
\midrule
w/o Gated+RL & \rank{3}{59.84} & \rank{2}{0.6331} & \rank{3}{60.66} & \rank{3}{0.5247} & \rank{3}{0.1118} \\
w/o RL & \rank{1}{\textbf{60.99}} & \rank{3}{0.6394} & \rank{2}{62.65} & \rank{2}{0.4632} & \rank{2}{0.0918} \\
\midrule
\textbf{Full} & \rank{2}{60.94} & \rank{1}{\textbf{0.6324}} & \rank{1}{\textbf{63.24}} & \rank{1}{\textbf{0.4522}} & \rank{1}{\textbf{0.0913}} \\
\bottomrule
\end{tabular*}
\endgroup
\end{table}

\subsection{Ablation Studies}
\label{sec:ablation}

We evaluate the contributions of motion-guided gating, displacement loss reweighting, and RL-based real-data weighting. We compare the pretrained model with three transfer variants: 
(i) \textit{w/o Gated+RL}, a standard transfer baseline that omits motion-guided gating, displacement loss reweighting, and RL weighting; 
(ii) \textit{w/o RL}, which incorporates gating and displacement reweighting while keeping the real-data loss weight fixed; and 
(iii) \textit{Full}, which additionally employs RL to dynamically adjust the shared real-data loss weight. 
All transfer variants are evaluated after 100,000 training updates.

\paragraph{Gating and displacement reweighting.}
Table~\ref{tab:ablation_stereo4d} compares the pretrained model and all three transfer variants on the Stereo4D test set.
Naive real-data transfer (\textit{w/o Gated+RL}) already yields
substantial gains over the pretrained model, increasing
dynamic-point APD from 36.95\% to 60.66\%.
Incorporating motion-guided gating and displacement loss
reweighting (\textit{w/o RL}) further improves dynamic-point
APD to 62.65\%, while reducing dynamic-point EPE from
0.5247 to 0.4632 and displacement EPE from 0.1118 to 0.0918.
Together, gating and displacement reweighting reduce displacement EPE on dynamic tracks by 17.9\% relative to naive real-data transfer.

These results support the joint effectiveness of selecting motion-relevant windows and strengthening displacement supervision, with the clearest gains on dynamic tracks.

\paragraph{RL-based real-data weighting.}
Building upon gating and reweighting, the \textit{Full} model leverages validation feedback to dynamically modulate the contribution of real-data supervision throughout training. Compared with \textit{w/o RL}, adaptive weighting further improves dynamic-point APD from 62.65\% to 63.24\% and reduces dynamic-point EPE from 0.4632 to 0.4522 (a 2.4\% relative reduction). Moreover, it achieves the lowest all-point EPE (0.6324) and displacement EPE (0.0913) across all variants, while maintaining virtually identical all-point APD (60.94\% vs. 60.99\%). This shows that adaptive weighting yields additional gains over fixed-weight transfer, particularly in refining dynamic-point localization accuracy.

\paragraph{Reward and training dynamics.}
Figure~\ref{fig:ablation_curves} illustrates the progression of cumulative validation rewards and Stereo4D validation errors over the course of training. All variants share identical initial-error normalization and reward weights, with Stereo4D, ADT, and PStudio contributing 70\%, 15\%, and 15\%, respectively. The \textit{Full} model achieves the highest final cumulative reward (0.2484), compared with 0.2358 for \textit{w/o~RL} and 0.1823 for \textit{w/o~Gated+RL}.

The validation curves further reveal that the \textit{Full} model achieves markedly lower dynamic-point EPE during the later stages of training, converging to 0.6112 compared with 0.6955 for \textit{w/o RL} (a 12.1\% reduction). Together with the held-out test results, these trends support adapting the real-data loss weight to validation feedback.

\setcounter{topnumber}{4}

\FloatBarrier
\section{Conclusion}
\label{sec:conclusion}

We have presented SIFT-4D, a selective transfer framework for learning feed-forward 4D reconstruction and tracking from real-world videos. Our approach combines motion-guided window filtering and displacement loss reweighting to strengthen motion supervision, while a validation-driven reinforcement learning controller dynamically adapts the contribution of real-world data throughout training. This closes the loop between model performance and supervision utilization. Experiments demonstrate leading aggregate tracking performance on WorldTrack and substantial gains on Stereo4D, alongside competitive camera pose estimation and static reconstruction. Ablation studies further confirm the joint effectiveness of motion-focused supervision and adaptive transfer control. Our findings highlight feedback-guided utilization of imperfect real-world supervision as a promising direction toward more capable 4D perceptions.

\clearpage
\endgroup
\section*{LLM Usage Statement}
We used OpenAI ChatGPT to assist with coding, drafting the manuscript, and language editing. The assistance covered generating the experiment and verification code. For the writing part, we use ChatGPT to help refine the abstract, introduction, method
description, and experimental analysis.
The authors are responsible for verifying all claims,
numerical results, references, and code, and take full
responsibility for the submitted work.

\FloatBarrier
\begingroup
\setlength{\parfillskip}{0pt plus 1fil}
\fontsize{8.5}{9.72}\selectfont
\pdfbookmark[0]{References}{sift.references}
\bibliographystyle{ieeenat_fullname}
\bibliography{references}
\endgroup
\flushcolsend
\clearpage
\raggedcolsend
\twocolumn[{%
  \centering
  \pdfbookmark[0]{Supplementary Material}{sift.supplement}
  {\fontsize{14}{16}\selectfont\bfseries\color{Ink}
  SIFT-4D: Learning Selective Transfer for Feed-forward 4D Reconstruction\\
  and Tracking in Real-world Videos\par}\vspace{4pt}
  {\fontsize{17}{20}\selectfont\bfseries\color{Ink}Supplementary Material\par}
  \vspace{4pt}%
}]
\appendix
\setcounter{figure}{0}
\setcounter{table}{0}
\setcounter{equation}{0}
\renewcommand{\theHfigure}{supp.\arabic{figure}}
\renewcommand{\theHtable}{supp.\arabic{table}}
\renewcommand{\theHequation}{supp.\arabic{equation}}

\raggedbottom
\linespread{.964}\selectfont
\setlength{\jot}{2pt}
\titlespacing*{\section}{0pt}{8pt plus 1pt minus 2pt}{4pt}
\titlespacing*{\paragraph}{0pt}{4pt plus 1pt minus 1pt}{.48em}
\setlength{\abovedisplayskip}{4pt plus 1pt minus 2pt}
\setlength{\belowdisplayskip}{4pt plus 1pt minus 2pt}

\section[Qualitative Analysis of Motion-Guided Selection]{Qualitative Analysis of\\Motion-Guided Selection}
\label{sec:supp_motion_selection}

\begin{figure}[!ht]
\centering
\includegraphics[width=\linewidth]{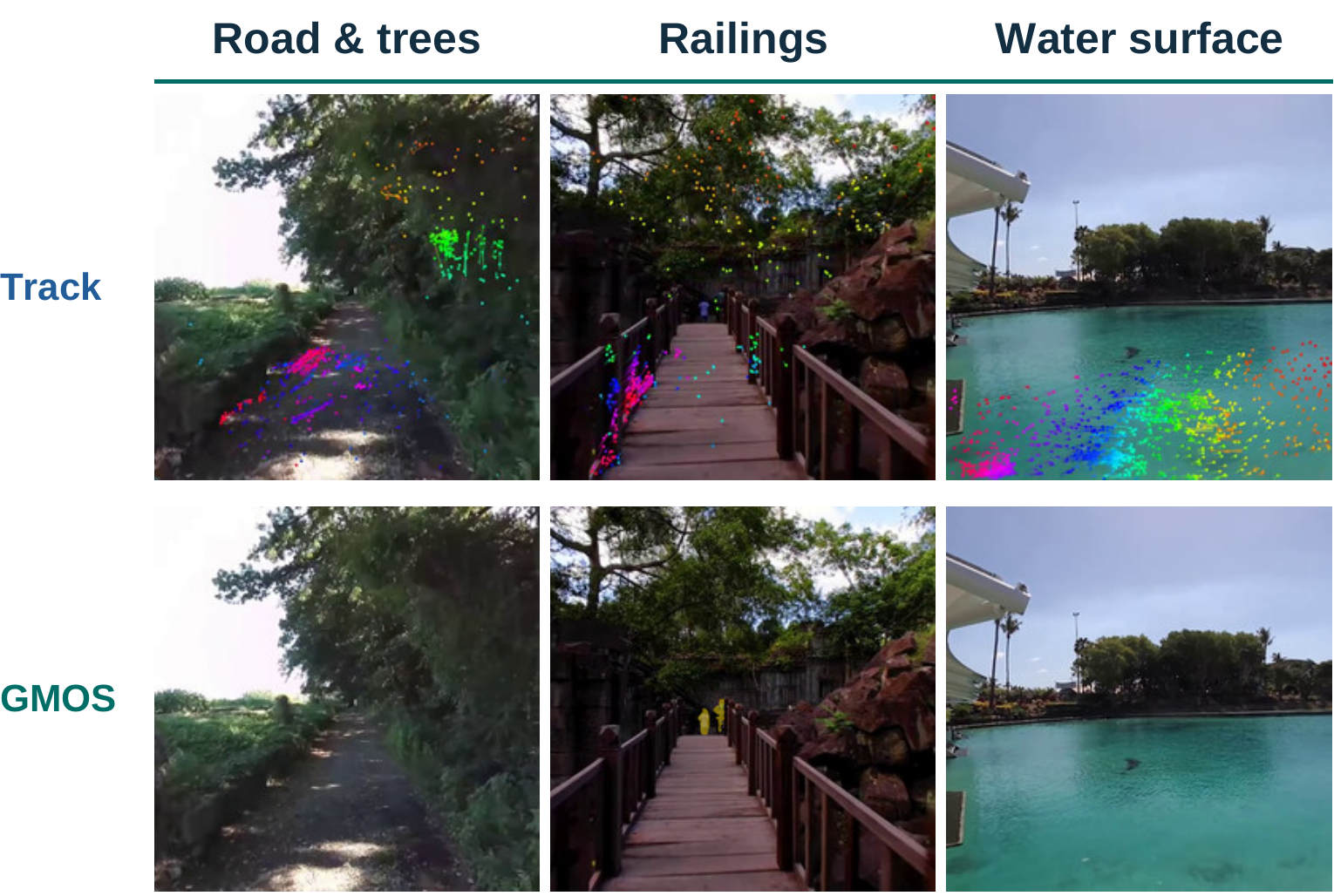}
\caption{\textbf{GMOS-guided motion selection.}
    Columns show a road and surrounding trees, railings,
    and a water surface, respectively.
    Top: colored trajectory tails visualize motion-labeled
    points, including spurious background motion and unstable
    water-surface tracks.
    Bottom: GMOS~\cite{xie2026gmos} motion masks (yellow),
    used to reject windows with insufficient object motion
    and give greater weight to tracks on moving objects within the selected video windows.}
\label{fig:supp_gmos_filtering}
\end{figure}

Fig.~\ref{fig:supp_gmos_filtering} illustrates how
GMOS~\cite{xie2026gmos} helps identify unreliable motion
annotations in real-world videos. In the top row, colored
trajectory tails indicate points labeled as moving.
The first example shows motion-labeled tracks on the road
and surrounding trees, while the second contains spurious
motion on stationary railings. The third example shows
unstable trajectories on the water surface. These cases
illustrate how noisy pseudo-labels can introduce misleading
supervision for learning object motion.

The bottom row shows the motion regions identified by GMOS,
highlighted in yellow. GMOS selects the people in the middle
example, while the background trajectories discussed above
fall outside its selected motion regions. We use these masks
to guide both window-level selection and track-level weighting.
Windows with insufficient GMOS-supported object motion can
be rejected entirely by the gating mechanism. Within retained
windows, tracks associated with the selected motion regions
receive higher displacement-loss weights. This allows our
method to filter out unsuitable training windows and avoid
placing additional emphasis on unreliable background tracks.

\begin{figure*}[t]
\centering
\includegraphics[width=\linewidth]{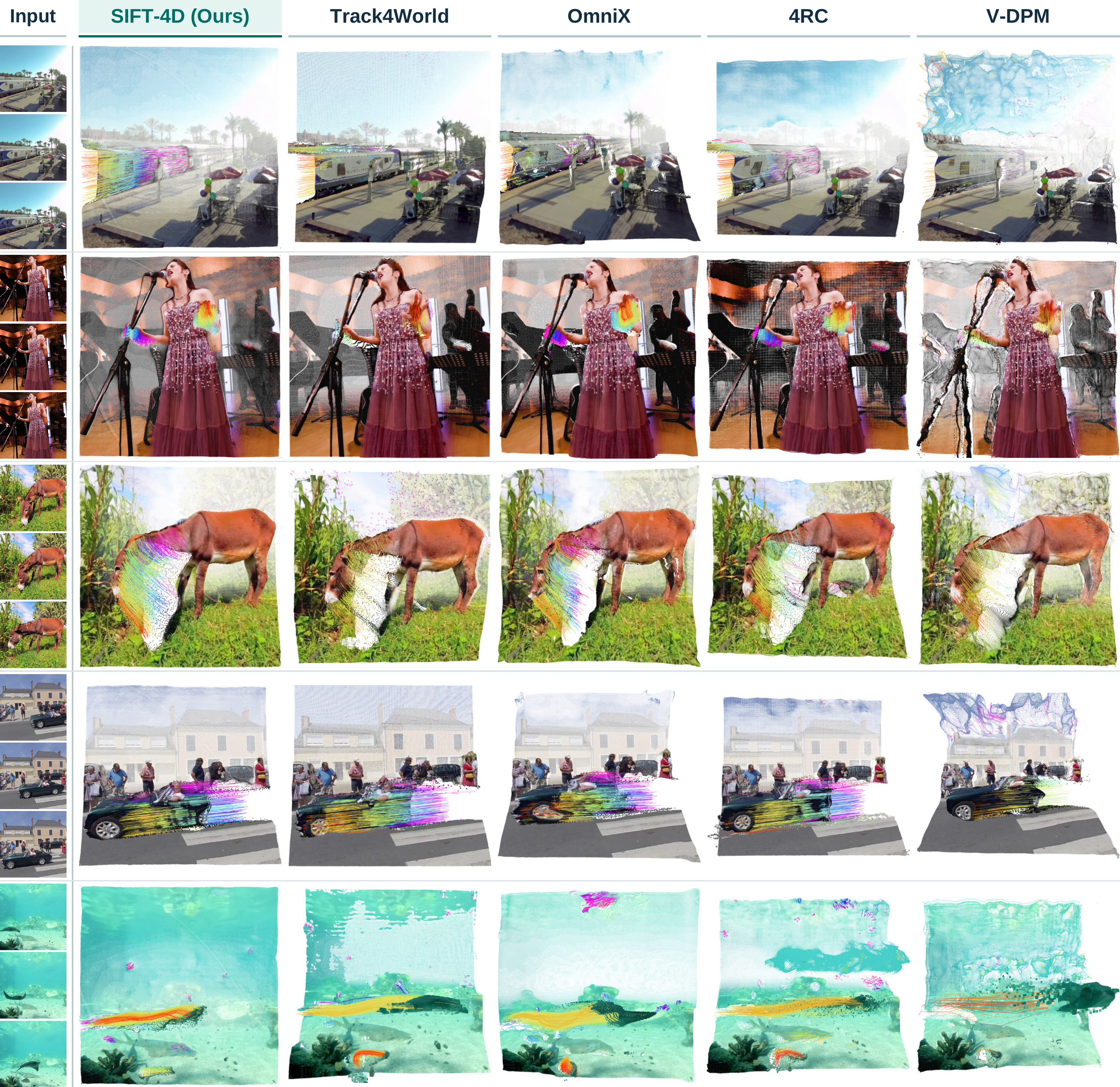}
\caption{\textbf{Qualitative comparison of 4D reconstruction and tracking on real-world Stereo4D~\cite{jin2025stereo4d} videos.}
SIFT-4D predicts more coherent foreground trajectories while better preserving the 3D geometry of moving objects.}
\label{fig:supp_stereo4d_tracking}
\end{figure*}

\section[Qualitative Comparisons on Real-World Videos]{Qualitative Comparisons\\on Real-World Videos}
\label{sec:supp_qualitative}

We present qualitative comparisons against recent state-of-the-art methods: Track4World~\cite{lu2026track4world}, OmniX~\cite{jiang2026omnix}, 4RC~\cite{luo20264rc}, and V-DPM~\cite{sucar2026vdpm}, visualizing both 3D geometry reconstruction and world-coordinate point tracking relative to the first frame. All methods are compared on real-world sequences from DAVIS~\cite{ponttuset2017davis} and Stereo4D~\cite{jin2025stereo4d}.

\begin{figure*}[t]
\centering
\includegraphics[width=\linewidth]{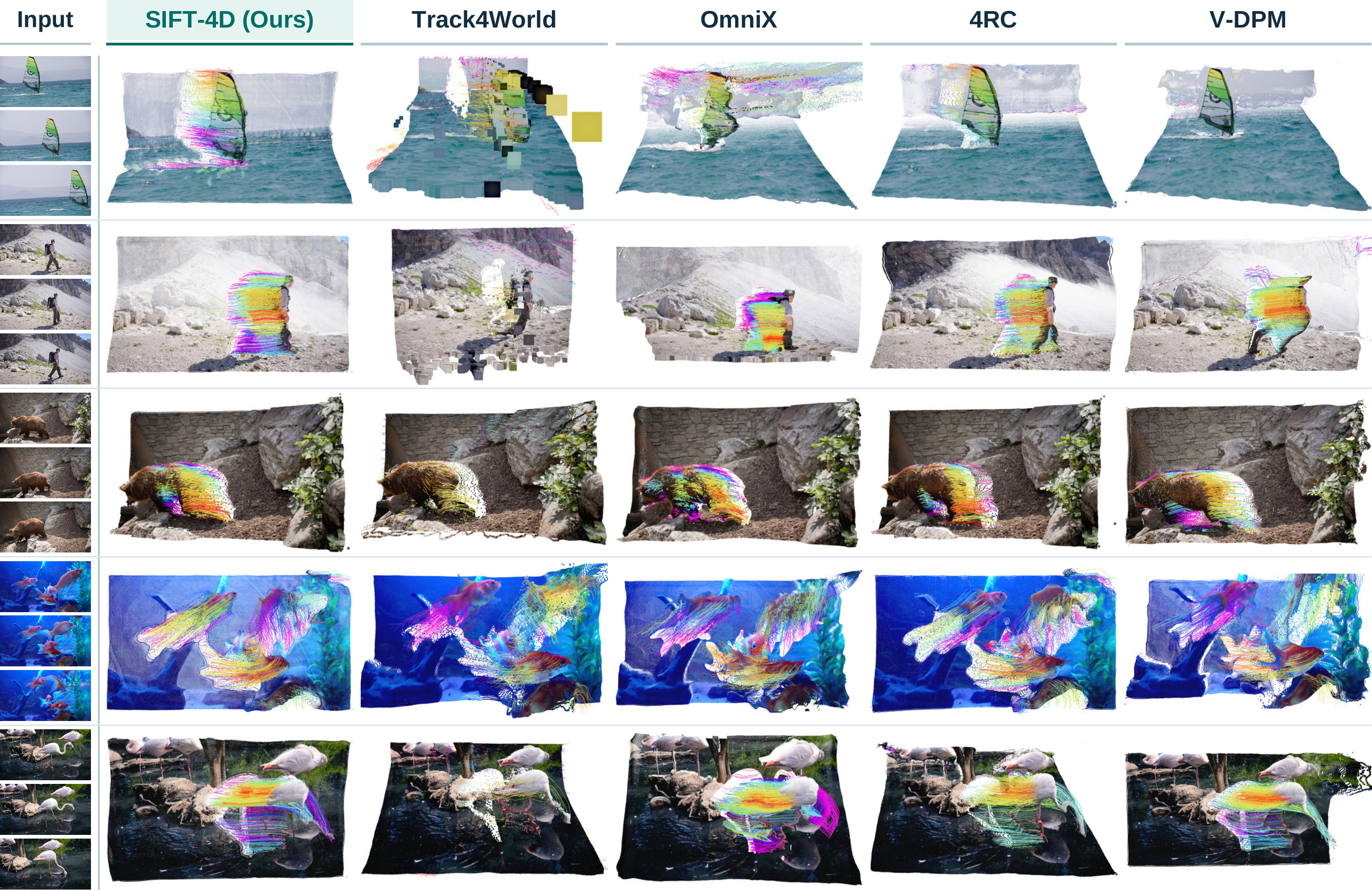}
\caption{\textbf{Qualitative comparison of 4D reconstruction and tracking on in-the-wild DAVIS~\cite{ponttuset2017davis} scenes.}
Our method generalizes more effectively to diverse real-world scenes, yielding smoother trajectories and more accurate scene geometry.}
\label{fig:supp_davis_tracking}
\end{figure*}

Fig.~\ref{fig:supp_stereo4d_tracking} showcases Stereo4D examples spanning human and animal motion, moving vehicles, and an underwater scene. Across these examples, SIFT-4D produces coherent foreground trajectories that accurately follow subject motion while preserving the overall background structure. Furthermore, our method maintains the 3D geometry of moving objects, whereas competing methods suffer from structural collapse in these dynamic regions. Fig.~\ref{fig:supp_davis_tracking} further compares results on more challenging, in-the-wild DAVIS~\cite{ponttuset2017davis} scenes. These sequences introduce novel appearances and dynamics. SIFT-4D consistently recovers smooth foreground trajectories alongside accurate background geometry. In contrast, competing baselines frequently fail to capture subject motion or reconstruct distorted scene geometry, demonstrating that our approach generalizes effectively to diverse real-world environments.

\section{Details on the Stereo4D Benchmark} \label{sec:supp_stereo4d_benchmark}
We construct the benchmark by augmenting the original Stereo4D annotations~\cite{jin2025stereo4d} with trajectory-level labels that distinguish moving objects from the static background. For each sequence, we manually annotate bounding boxes around moving objects in the first frame to initialize the SAM2 video predictor~\cite{ravi2024sam2}. SAM2 propagates these object masks across the sequence, to create a binary motion mask for each frame. We then project each world-coordinate 3D point into the corresponding image plane using the labeled camera parameters and depths. A trajectory is labeled as dynamic if at least one of its valid projections falls within a moving-object mask. This label applies to the entire trajectory, even when the object briefly stops moving. 

The resulting benchmark comprises 50 clips sampled from distinct source videos, each spanning 24 consecutive frames. Any source videos used for controller validation are strictly excluded from this test split. We initialize queries from valid reference points in the first frame. All methods use the same test clips, query trajectories, and dynamic-point annotations.

\section{Details on the RL-based controller}
\label{sec:supp_controller}
A central challenge in our validation-based RL framework is the difficult credit assignment under sparse rewards: each validation evaluation summarizes the cumulative effect of multiple real-world samples, making it difficult to attribute performance shifts to individual samples or loss terms. We therefore adopt a low-dimensional controller that modulates a single shared weight on real-data supervision. At control step $k$, the controller samples a scalar log-weight $a_k$ and clips its exponential to the allowed range of real-data loss weights.
\begin{equation}
\lambda_k
=
\operatorname{clip}
\left(
\exp(a_k),\lambda_{\min},\lambda_{\max}
\right),
\label{eq:supp_controller_weight}
\end{equation}
where $\lambda_{\min}=0.1$ and $\lambda_{\max}=10$. This scalar scales the entire training objective of accepted real-video clips, encompassing both geometry and motion supervision.

In our experiment, we fix $K=250$ model updates before the resulting validation gain is evaluated. This choice balances the feedback responsiveness against validation overhead while giving the chosen weight sufficient steps to influence optimization. Across $U=100{,}000$ total transfer updates, this schedule yields a total of $400$ controller updates.

\paragraph{Details on the state and action.}
Given the limited number of reward signals, we use a compact policy network with few trainable parameters. Given the validation state $\mathbf{s}_k$, the policy outputs the mean of a Gaussian action distribution:
\begin{equation}
\begin{aligned}
\mathbf{h}_k
&=
\tanh(\mathbf{W}_1\mathbf{s}_k+\mathbf{b}_1),\\
\mu_\phi(\mathbf{s}_k)
&=
c_\mu\tanh(\mathbf{w}_2^\top\mathbf{h}_k+b_2),\\
a_k
&\sim
\mathcal{N}
\left(\mu_\phi(\mathbf{s}_k),\sigma_k^2\right).
\end{aligned}
\label{eq:supp_controller_network}
\end{equation}
The network takes a six-dimensional state vector, applies a single hidden layer of $16$ units, and predicts a scalar mean for the global log-weight. We set $c_\mu=1.5$ and initialize the output weights and bias to zero so that the initial action mean is zero ($\lambda_0 = 1$). The policy network is trained via an Adam optimizer with a learning rate of $10^{-3}$.

The six-dimensional state vector combines normalized training progress with validation errors measured relative to the pre-transfer initialization. We track $Q=5$ metrics in a fixed order: all-point EPE, dynamic-point EPE, and dynamic displacement EPE on Stereo4D~\cite{jin2025stereo4d}, followed by all-point EPE on ADT~\cite{pan2023adt} and PStudio~\cite{joo2015panoptic}, all computed after applying global median-scale alignment to the predicted tracks.

Letting $E_{k,q}$ denote metric $q$ at control step $k$ and $E_{0,q}$ its initial pre-transfer value, the state is constructed as:
\begin{equation}
\begin{aligned}
p_k
&=
\frac{kK}{U},\\
z_{k,q}
&=
\frac{E_{k,q}}{E_{0,q}}-1,\\
\mathbf{s}_k
&=
[p_k,z_{k,1},\ldots,z_{k,Q}]^\top.
\end{aligned}
\label{eq:supp_controller_state}
\end{equation}
Negative values of $z_{k,q}$ indicate error reduction relative to initialization, whereas positive values indicate degradation. Including $p_k$ allows the policy to distinguish different stages of transfer, since the same weight can affect optimization differently early and late in training.

\paragraph{Details on the validation set.} 
We construct a fixed validation set comprising $16$ Stereo4D~\cite{jin2025stereo4d} clips ($24$ consecutive frames each), as well as $8$ ADT~\cite{pan2023adt} and $8$ PStudio~\cite{joo2015panoptic} clips ($64$ consecutive frames each, respectively). Notably, all validation clips are strictly disjoint from the test scenes of their respective datasets. During validation forward passes on ADT~\cite{pan2023adt} and PStudio~\cite{joo2015panoptic}, the model processes all $64$ input frames but evaluates predictions only at target timestamps with a stride of $8$ to reduce inference overhead.

After each validation round, we use the observed reward to update the policy that generated the preceding interval's action. We subtract a moving-average reward baseline to obtain the advantage and perform one policy-gradient update:
\begin{equation}
\begin{aligned}
A_k
&=
r_k-b_k,\\
\mathcal{L}_{\pi}^{(k)}
&=
-A_k\log\pi_\phi(a_k\mid\mathbf{s}_k),\\
b_{k+1}
&=
\rho_b b_k+(1-\rho_b)r_k.
\end{aligned}
\label{eq:supp_controller_update}
\end{equation}
We initialize $b_0=0$ and set $\rho_b=0.9$.
This baseline summarizes rewards from previous intervals
and helps reduce the variance of the policy-gradient estimate
without a separate value network. 

\paragraph{Details on the exploration schedule.}
To support policy-gradient learning, we introduce exploration around the predicted mean, allowing the controller to test alternative actions and adjust the policy based on their rewards. Specifically, we add zero-mean Gaussian noise to the predicted log-weight, enabling exploration of both weaker and stronger real-data supervision. The noise standard deviation follows a predefined schedule that maintains exploration early in training and gradually reduces random fluctuations during later refinement. In the first half of transfer, we hold the exploration standard deviation constant to sustain exploration while the reconstruction model adapts to real-data supervision. Keeping this exploration strength fixed makes it independent of noisy early rewards. In the second half, we gradually reduce the standard deviation through cosine annealing to limit random fluctuations in real-data weighting as training approaches convergence:
\begin{equation}
\begin{aligned}
u_k
&=
\frac{p_k-p_c}{1-p_c},
\qquad p_k\geq p_c,\\
\sigma_k
&=
\sigma_{\min}
+
\frac{\sigma_{\max}-\sigma_{\min}}{2}
\left[1+\cos(\pi u_k)\right].
\end{aligned}
\label{eq:supp_controller_exploration}
\end{equation}
where $p_c$ marks the start of annealing, and
$\sigma_{\max}$ and $\sigma_{\min}$ specify the initial and
final standard deviations. We set $p_c=0.5$,
$\sigma_{\max}=0.5$, and $\sigma_{\min}=0.125$.
Thus, $\sigma_k$ remains at $0.5$ for the first $50{,}000$
model updates and decreases smoothly toward $0.125$ over
the remaining $50{,}000$ updates. 
Throughout both stages, the policy mean
$\mu_\phi(\mathbf{s}_k)$ is updated after each validation
round, while the exploration standard deviation follows
the predefined schedule. A fresh action is sampled at each
control boundary and held fixed for the next $K$ model updates.

\FloatBarrier
\section{Additional Training Details}
\label{sec:supp_training}

During pretraining on the original six data domains, we optimize the reconstruction model using AdamW with a peak learning rate of $2\times10^{-5}$, $\beta = (0.9, 0.95)$, and a weight decay of $0.05$. The learning rate warms up linearly over the first $1{,}000$ optimizer steps and follows a cosine decay schedule to zero across all trainable parameter groups. The depth, ray, source-frame point-map, and target-time dynamic point-map losses each have a fixed weight of one throughout pretraining. 

During transfer, clips from the original training mixture retain these unit loss weights. For accepted real-video clips, the depth, ray, and source-frame point-map losses retain unit weights, while the target-time dynamic point-map weight is reduced to $0.2$ and a displacement loss is added with weight $1$. Within the displacement loss, tracks inside GMOS motion regions receive a relative weight of $10$, whereas remaining tracks receive a weight of $1$. All loss coefficients remain fixed throughout transfer, while the RL controller applies an additional shared scalar weight to the total real-video objective to control how much real data contributes to each training update.

To maximize GPU utilization on shorter sequences, we dynamically scale the per-GPU batch size based on the sampled sequence length. Given an input-view budget $M$ and $F$ input views per clip, the local batch size is set to $B_{\mathrm{GPU}}=\max(1,\lfloor M/F\rfloor)$. With $M=18$ and $F \in [2, 18]$, each GPU processes between one clip (for $F=18$) and nine clips (for $F=2$) per iteration. All clips within a local batch share the same sequence length and aspect ratio, so we can batch short clips together and process long sequences individually.

\section{Limitations and future work}
\label{sec:supp_limitations}

Our controller adjusts the overall contribution of real-data supervision through a shared loss weight. Although this coarse-grained control improves transfer, it does not adapt the weights of individual samples, which may differ substantially in annotation quality and training value. Extending the controller to sample-level selection and weighting could enable more precise use of heterogeneous real-world data.

Another promising direction is to use more capable foundation models to improve annotation accuracy and extend supervision to a wider range of scenes and motion patterns. However, automatically generated annotations will still vary in reliability. Estimating annotation confidence is therefore important for selective transfer, as it would allow the model to account for uncertainty when selecting and weighting training samples. A confidence-aware controller that learns to balance abundant yet noisy annotations against fewer, more accurate ones across different training stages is left for future work.

\end{document}